\documentclass[10pt,twocolumn,letterpaper]{article}

\usepackage[pagenumbers]{cvpr} % To force page numbers, e.g. for an arXiv version
\usepackage{multirow} 
\usepackage{booktabs,graphicx,makecell}
\usepackage[most]{tcolorbox}
\usepackage{xr}

\newif\ifwithsupp
\withsupptrue   % main + supp
\ifwithsupp\else
\fi
\definecolor{cvprblue}{rgb}{0.21,0.49,0.74}
\usepackage[pagebackref,breaklinks,colorlinks,allcolors=cvprblue]{hyperref}

\usepackage{bm}
\newcommand{\redbf}[1]{\textcolor{red}{\bf #1}}

\newcommand{\ourmethod}{VMLA\xspace}

\def\confName{CVPR}
\def\confYear{2027}

\title{Motion-Language Alignment Without Paired Motion-Text Supervision}

\author{
Kaname Yokoyama \quad Norimichi Ukita\\
Toyota Technological Institute\\
Nagoya, Japan
}
\begin{document}
\maketitle

\begin{abstract}
Learning motion--language embeddings typically requires costly paired annotations that limit scalability and generalization.
We propose a method that transfers knowledge from a frozen video–language model through automatically constructed motion–video pairs, without paired motion–text annotations.
Our Kinematic-to-Language Grounding (KLG) complements this transfer with supervision derived from skeletal kinematics.
KLG aligns fundamental motion components with language-defined semantic axes and improves the grounding of body-related spatial attributes
%, including motion direction and body-part laterality,
beyond video-mediated transfer alone.
A unified skeletal representation enables joint training on heterogeneous 2D and 3D motion datasets.
Without motion–text annotations, our method outperforms supervised models across three zero-shot retrieval and emotion classification benchmarks.
Our method fine-tuned with only 5\% of HumanML3D motion--text pairs further surpasses several fully supervised models on selected in-domain retrieval metrics.
Our code and pretrained models will be made publicly available.
\end{abstract}

%----------------------------------------------------------------

\section{Introduction}
\label{sec:intro}

Motion-Language Embedding Models (MoLEMs) map human motions and language into a shared embedding space.
They support motion--text retrieval~\cite{MoPatches,TMR,SGAR,PST_Learning,LAVIMO,MotionBind}, the evaluation of motion generation~\cite{MoLingo_T2M,MoMask_T2M,UniMo_T2M,SnapMoGen_T2M,MotionGPT_T2M}, and embedding-based guidance for motion generation~\cite{motion_style_slider_T2M,Lamp}.

\begin{figure}[t]
  \begin{center}
    \includegraphics[width=\columnwidth]{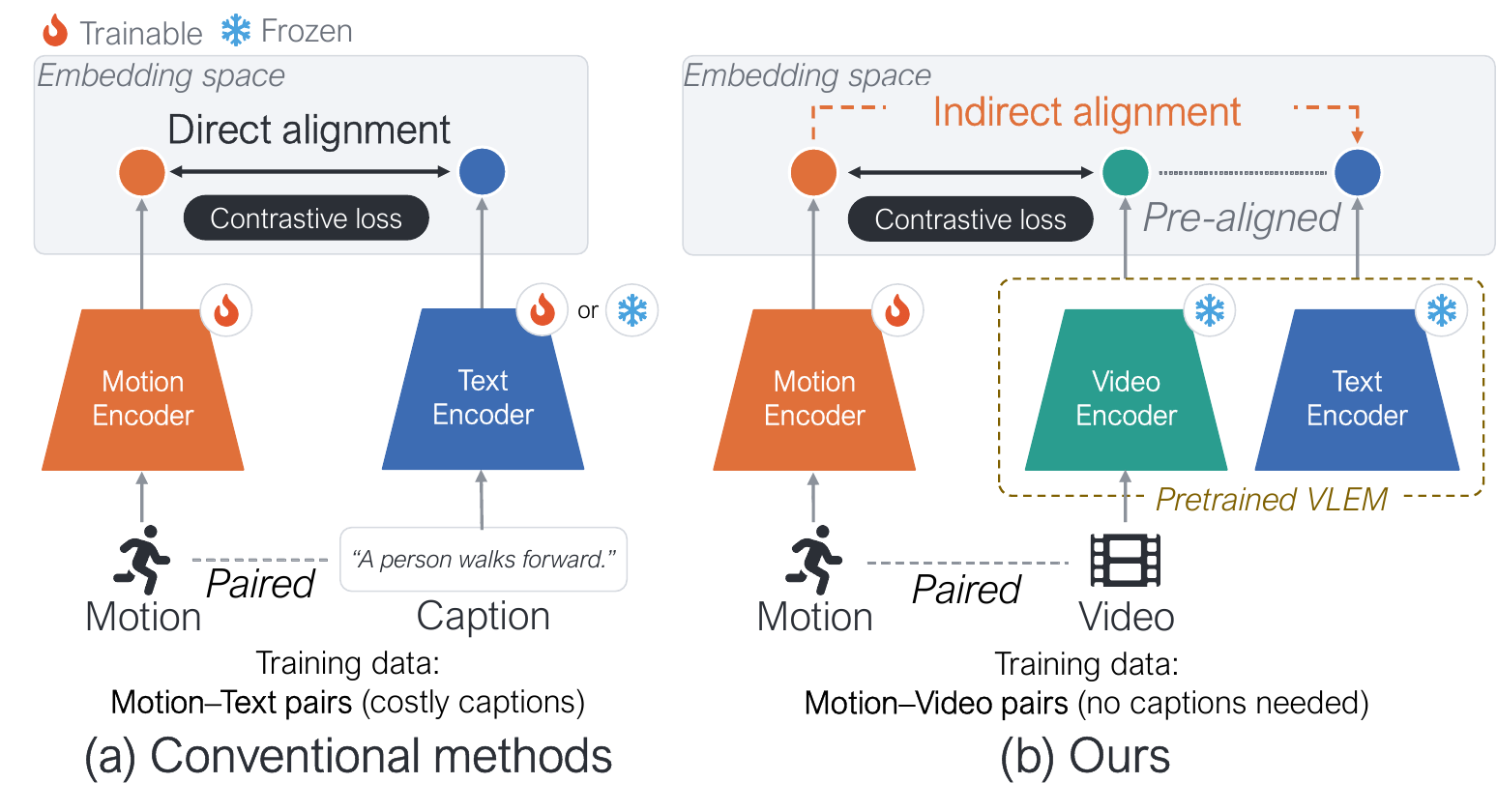}
  \end{center}
  \vspace{-2mm}
  \caption{
  %\textbf{Comparison with conventional motion--language embedding learning.}
  \textbf{Motion--language embedding learning.}
  (a) Conventional methods~\cite{SGAR, MoPatches,TMR,MotionBind,PST_Learning,LAVIMO} directly align motion and text with motion--text pairs.
  (b) \ourmethod aligns a motion encoder to a frozen VLEM using only motion--video pairs, so motion is aligned to text indirectly, with no captions.}
  \label{fig: abstract}
  \vspace*{-2mm}
\end{figure}

Most existing MoLEMs rely on paired motion--text data for training (Fig.~\ref{fig: abstract} (a)).
While motion--text correspondence is inherently many-to-many, the limited captions per motion in existing datasets cannot fully capture this diversity~\cite{HumanML3D,KIT-ML}.
Differences in description styles and semantic granularity also hinder cross-dataset generalization, even when multiple datasets are combined~\cite{TMR++}.
Collecting 3D motions and annotating them with text at the scale of image--text datasets~\cite{Image_text_dataset_LAION,DataComp_Image_Text_dataset,CC12M_Image_Text_dataset} requires considerable effort.

We propose Video-mediated Motion--Language Alignment (\ourmethod), a novel method for training MoLEMs using automatically constructed motion--video pairs rather than paired motion--text annotations.
Building on indirect alignment via a shared modality, \ourmethod transfers semantic knowledge from a frozen Video--Language Embedding Model (VLEM) pretrained on large-scale video--text datasets.
Unlike video-assisted MoLEMs that use motion--text pairs~\cite{MotionBind,LAVIMO}, \ourmethod aligns motion embeddings with video embeddings in the pretrained video--language space (Fig.~\ref{fig: abstract} (b)).
We construct motion--video pairs by estimating motions from videos or rendering motions into videos.
\ourmethod also employs a unified skeletal representation to enable training on heterogeneous 2D and 3D motion datasets.

%However, our preliminary observations (Sec.~\ref{sec:prelim}) reveal the potential and limitations of video-mediated transfer. The motion student surpasses the video teacher in cross-modal retrieval. However, video-mediated transfer alone does not reliably ground motion direction and body-part laterality in language, even when related information is linearly decodable from the embeddings.
Our preliminary observations (Sec.~\ref{sec:prelim}) reveal the potential and limitations of this video-mediated transfer.
The motion encoder trained through this transfer, which we call the student, surpasses the frozen VLEM video encoder, which serves as the teacher, in cross-modal retrieval.
However, the transferred motion embeddings do not reliably ground motion direction and body-part laterality in language, even when related information is linearly decodable from them.

To address this grounding gap, we propose Kinematic-to-Language Grounding (KLG).
KLG derives soft attribute targets from skeletal kinematics and directly aligns motion embeddings with semantic axes defined by differences between fixed phrase embeddings.
This grounds body rotation, arm and leg motions, and whole-body translation in language without motion-specific text annotations.
These fundamental motion components complement the broader semantics transferred through video.

Our main contributions are summarized as follows:
\begin{enumerate}
    \item \textbf{Knowledge Transfer without Motion--Text Annotations:}
    We propose \ourmethod to learn motion--language embeddings by transferring knowledge from pretrained VLEMs via automatically constructed motion--video pairs without paired motion--text annotations.
    %\ourmethod can also leverage heterogeneous 2D and 3D motion datasets through a unified skeletal representation.

    \item \textbf{Kinematic-to-Language Grounding (KLG) of Fundamental Motions:}
    Our KLG complements video-mediated transfer by directly aligning motion embeddings with language-defined semantic axes using kinematics-derived soft targets for fundamental motion components, without motion-specific text annotations.
    
    \item \textbf{Zero-Shot Generalization and Few-Shot Adaptation:}
    Without motion--text annotations, \ourmethod outperforms supervised MoLEMs across zero-shot benchmarks.
    \ourmethod fine-tuned with only 5\% of the training pairs surpasses most fully supervised MoLEMs in R@5.
\end{enumerate}

%----------------------------------------------------------------

\section{Related Work}
\label{sec:related}

\subsection{Motion-Language Embedding Models}

Most MoLEMs, such as TMR~\cite{TMR}, rely on paired motion--text supervision.
SGAR~\cite{SGAR} and PST~\cite{PST_Learning} improve fine-grained motion--language alignment using such annotations.
MotionCLIP~\cite{MotionCLIP} aligns motion representations with CLIP text and rendered-image embeddings and also examines training without the text loss.
Our focus is motion--language embedding learning through a frozen video--language teacher without paired motion--text annotations.

MotionBind~\cite{MotionBind} and LAVIMO~\cite{LAVIMO} incorporate video into multimodal alignment with paired motion--text supervision.
Unlike motion--text-supervised learning in MotionBind and LAVIMO, \ourmethod requires only automatically constructed motion--video pairs for semantic transfer without paired motion--text annotations.
Whereas PoseScript~\cite{PoseScript} converts geometric pose relations into text, KLG uses kinematics-derived attribute scores to align motion embeddings with language-defined semantic axes.

\subsection{Multimodal Embeddings and Alignment}
%\subsection{Video-Language Embedding Models and Transfer}

VideoCLIP~\cite{VideoCLIP_VLM} learns a shared video--text embedding space through contrastive learning.
More recent VLEMs~\cite{Qwen3-vl_embedding_VLM,WeMM_VLM} demonstrate strong generalization through large-scale multimodal training.
Beyond video--text alignment, pretrained semantic spaces can support indirect alignment through a common anchor modality.
ImageBind~\cite{ImageBind_VLM} demonstrates indirect alignment across modalities through an image anchor without requiring paired data for every modality pair.
LanguageBind~\cite{LanguageBind_VLM} uses language as a common anchor and learns from modality--text pairs.
In contrast, \ourmethod learns skeletal motion--language embeddings without paired motion--text annotations by aligning motion with video in a frozen VLEM embedding space.

%----------------------------------------------------------------

\section{Preliminary Observations}
\label{sec:prelim}

\paragraph{Setting.}
To examine video-mediated motion--language alignment, we train Ours (Base), defined as a simple model without the additional components introduced in Sec.~\ref{sec:method} (i.e., Frozen-Teacher Bank, CSLS, and KLG), on HumanML3D using only the motion--video contrastive loss in Eq.~(\ref{eq:loss_align}).
This loss aligns motion representations with video embeddings extracted from a pretrained VLEM by pairing each motion with a video rendered from it; see Sec.~\ref{sec:method:align} for details.
We compare the student Motion Encoder with its pretrained teacher Video Encoder in bidirectional cross-modal retrieval (Table~\ref{tab:prelim_retrieval}).
Further details and experiments appear in 
Sec.~\ref{subsec:setup} and Appendix~\ref{sec:prelim_supp}.

\begin{table}[t]
  \centering
  \caption{\textbf{Student (motion) vs.\ teacher (video)} on the HumanML3D test set.
  The student outperforms its teacher.}
  \vspace*{-2mm}
  \label{tab:prelim_retrieval}
  \setlength{\tabcolsep}{3pt}
  \footnotesize
  \begin{tabular}{@{}llcccccc@{}}
    \toprule
    & & \multicolumn{3}{c}{Text$\to$Video/Motion} & \multicolumn{3}{c}{Video/Motion$\to$Text} \\
    \cmidrule(lr){3-5}\cmidrule(l){6-8}
    Teacher & Modality & R@1 & R@5 & MedR & R@1 & R@5 & MedR \\
    \midrule
%    Qwen3-VL & Video & 31.39 & 85.40 & 3.20 & 22.88 & 72.22 & 4.80 \\
%             & Motion & \redbf{37.73} & \redbf{87.82} & \redbf{2.41} & \redbf{36.79} & \redbf{89.12} & \redbf{2.32} \\
%    \midrule
    WeMM     & Video & 43.34 & 79.54 & 2.00 & 25.07 & 57.50 & 4.20 \\
             & Motion & \redbf{46.03} & \redbf{82.96} & \redbf{1.77} & \redbf{44.96} & \redbf{80.54} & \redbf{1.84} \\
    \bottomrule
  \end{tabular}
  \vspace*{-2mm}
\end{table}

{\bf Observation 1: The motion student surpasses its video teacher.}
As shown in Tab.~\ref{tab:prelim_retrieval}, a student outperforms its teacher in both directions despite training solely through contrastive alignment with the teacher's video embeddings.
This suggests transferring knowledge from a VLEM involves more than simply imitating the teacher.

{\bf Observation 2: The student rearranges the embedding geometry.}
We analyze embedding geometry.
While video embeddings are concentrated in a narrow region, motion embeddings are less concentrated around a common direction, as indicated by the smaller norm of the mean embedding vector (0.063 for motion vs. 0.877 for video) and lower inter-sample cosine similarity (0.003 for motion vs. 0.767 for video).
The former measures concentration around a common direction, while the latter measures average sample alignment; lower values for motion indicate a wider spread of embedding directions.
These results suggest that the student suppresses shared directions.
Consistent with this interpretation, centering video embeddings using the mean vector from the training split improves Video-to-Text retrieval performance from 25.07\% to 39.58\%.

This difference in embedding geometry is reflected in retrieval hubness, where a few gallery items repeatedly appear among the nearest neighbors of many queries.
For retrieval against the same text gallery, the skewness of the top-10 occurrence distribution is 9.53 for video queries and 3.27 for motion queries. The maximum occurrence drops from 865 to 174.
This is the retrieval direction in which the student achieves the largest improvement over its teacher (Observation 1).
Although these observations do not establish causality, they suggest that reduced hubness in motion representations may relate to improved retrieval performance.

{\bf Observation 3: Body-related spatial attributes are not reliably grounded in language.}
Lee et al.~\cite{Which_Way_Did_It_Move?} found that Vision-Language Models (VLMs) struggle to distinguish motion directions.
Motivated by this finding, we investigate whether body-related spatial attributes are preserved in the transferred motion representations and aligned with their linguistic meanings.

%We extract a subset of HumanML3D motions whose captions contain ``left,'' ``right,'' ``forward,'' or ``backward.'' In this subset, 89\% of captions describe body-part laterality (e.g., ``left arm'' or ``right leg'').
We select HumanML3D motions whose captions contain ``left,'' ``right,'' ``forward,'' or ``backward.''
Among captions containing ``left'' or ``right,'' 89\% describe body-part laterality (e.g., ``left arm'').
This highlights the importance of body-part laterality beyond the motion directions studied by Lee et al.
To assess their grounding, we assign binary labels to captions without distinguishing body-part laterality from motion direction.
We train separate linear probes on motion and video embeddings to classify forward/backward and left/right.
Motions with captions containing both opposing words are excluded from linear-probe training.
The probes show that forward/backward attributes are linearly decodable from teacher and student embeddings, with accuracies of 67.7\% and 68.3\%, respectively.
Both teacher and student perform near chance for left/right (55.9\% and 56.6\%, respectively).
%Using the text prompts ``left,'' ``right,'' ``forward,'' and ``backward'' for zero-shot classification of body-related spatial attributes, the teacher and student perform near chance level for forward versus backward (0.53 vs. 0.54) and left versus right (0.47 vs. 0.47).
Using the text prompts ``left,'' ``right,'' ``forward,'' and ``backward'' for zero-shot classification of body-related spatial attributes, accuracies are 52.8\% (teacher) and 56.9\% (student) for forward/backward, and 47.4\% (teacher) and 46.6\% (student) for left/right.

Despite the retrieval gains in Observation 1, video-mediated transfer does not align body-related spatial attributes well with language, even when information is linearly decodable from embeddings.
The prevalence of laterality descriptions and near-chance left/right results suggest weak grounding of body-part laterality.
These observations hold with Qwen3-VL as another VLEM (Appendix~\ref{sec:prelim_supp}).
This motivates explicit grounding of arm and leg laterality alongside whole-body motion direction.
Thus, \ourmethod complements the semantic knowledge transferred from the teacher with supervision grounded in skeletal geometry.

%----------------------------------------------------------------

\section{Method}
\label{sec:method}

\begin{figure*}[t]
  \begin{center}
    \includegraphics[width=\textwidth]{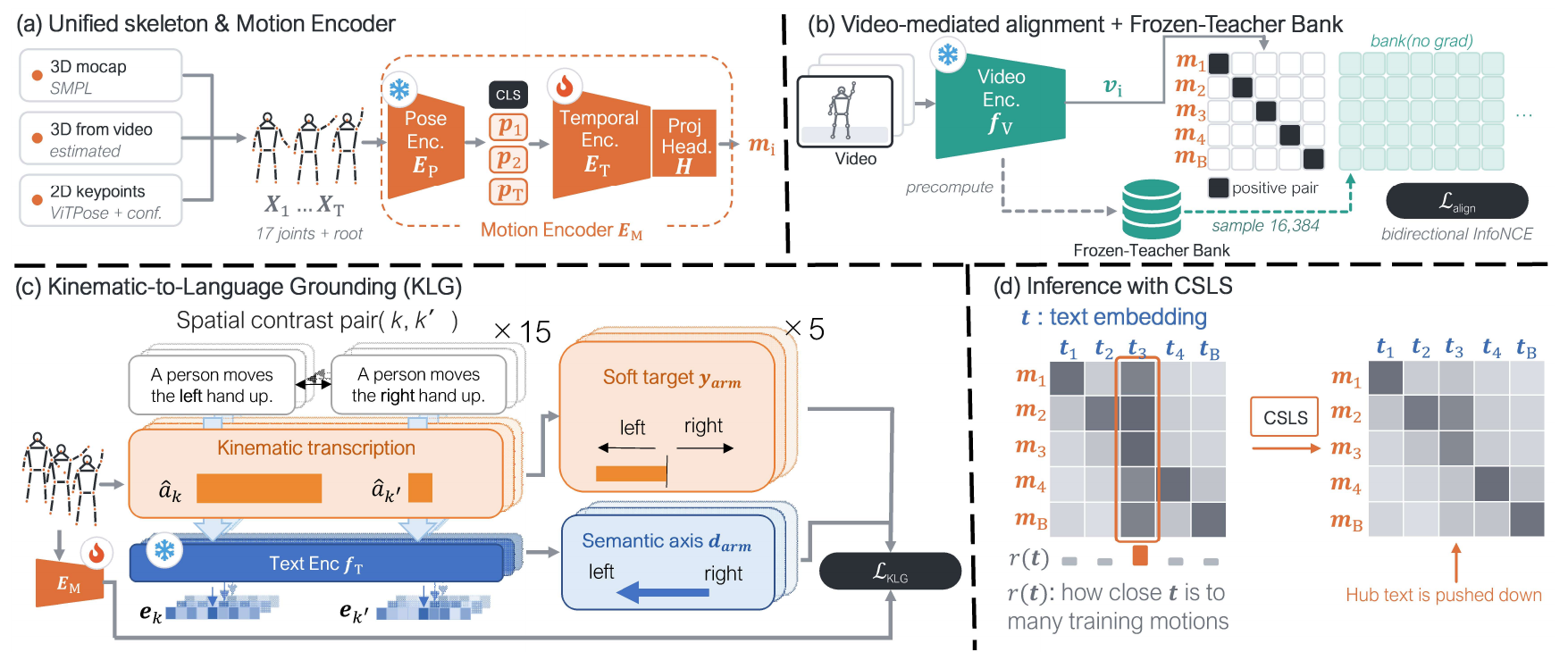}
  \end{center}
  \vspace{-4mm}
  \caption{Overview of the proposed method. (a) Unified skeletal representation and motion encoder. (b) Video-mediated alignment with a Frozen-Teacher Bank. (c) Kinematic-to-Language Grounding (KLG). (d) Motion-to-text retrieval with CSLS.}
  \label{fig: overview}
  \vspace*{-2mm}
\end{figure*}

%\subsection{Overview}
%\label{sec:method:overview}

Figure~\ref{fig: overview} shows an overview of the proposed method.
Our Motion Encoder combines a frame-wise Pose Encoder, a temporal Transformer, and a projection head to map 2D or 3D motions in a unified COCO-based skeletal format into motion embeddings (Sec.~\ref{sec:method:encoder}).
The Motion Encoder is trained by aligning these embeddings with frozen video embeddings from the VLEM teacher (Sec.~\ref{sec:method:align}), as evaluated in Observation 1.
To mitigate hubness observed in Observation 2, a Frozen-Teacher Bank provides additional negatives for this alignment, and CSLS corrects similarities at inference.
To address the insufficient language grounding of body-related spatial attributes (Observation 3), we propose Kinematic-to-Language Grounding (KLG) (Sec.~\ref{sec:method:klg}).

%%%%%%%%%%%%%%%%%%%%%%%%%%%%%%%%%%%%%%%%%%%%%%%%%%%%%%%%%%%%%%%%%%%%%%

\subsection{Motion Encoder and Skeletal Representation}
\label{sec:method:encoder}

%\paragraph{Unified skeletal representation.}
{\bf Unified skeletal representation.}
To integrate datasets with different skeletal structures, we convert all motions into a unified representation based on the 17 COCO keypoints~\cite{COCO}.
For 3D motions, we convert motion data into SMPL representations~\cite{SMPL} and extract COCO-format 3D keypoints using the joint regressor employed in SPIN~\cite{SPIN}.
For 2D motions, human pose estimation (e.g., ViTPose~\cite{ViTPose}) extracts COCO-format 2D keypoints and per-joint detection confidence scores from videos.

Each frame is represented as a pose $X_{t} \in \mathbb{R}^{18 \times 3}$, consisting of 17 keypoint tokens, expressed relative to the root (e.g., pelvis), and one root trajectory token, representing the absolute root position. 
Each token contains three channels: $(x,y,z)$ for 3D motions and $(x,y,c)$ for 2D motions, where $c$ denotes the joint detection confidence for keypoints and is zero-padded for the root trajectory token.
Coordinates are normalized by the median torso length of each motion clip and subsequently standardized using dataset-wide statistics.
During training, we apply data augmentation to 3D motions by randomly rotating each sequence with a yaw angle in $[-180^\circ,180^\circ]$ and a pitch angle in $[0^\circ,60^\circ]$.
%, followed by normalization.

%\paragraph{Pose Encoder.}
{\bf Pose Encoder $E_{\mathrm P}$.}
$E_{\mathrm P}$ extracts a pose feature $\bm{p}_{t} = E_{\mathrm P}(X_{t}) \in \mathbb{R}^{512}$ through a CLS token.
$E_{\mathrm P}$ is shared for 2D and 3D inputs.
$E_{\mathrm P}$ is trained using a masked pose reconstruction strategy~\cite{MotionBERT}.
%inspired by MotionBERT~\cite{MotionBERT}.
With 15\% of the joints randomly masked, $E_{\mathrm P}$ is trained using a decoder on three tasks: 2D-to-2D reconstruction, 3D-to-3D reconstruction, and 2D-to-3D lifting from orthographic 2D projections.
This pretraining helps $E_{\mathrm P}$ learn a shared representation for heterogeneous 2D and 3D pose inputs.
Afterward, $E_{\mathrm P}$ is frozen.

%\paragraph{Temporal Encoder.}
{\bf Temporal Encoder $E_{\mathrm T}$.}
We use a Transformer-based temporal encoder to model temporal dependencies in the sequence of pose features $P = [\bm{p}_{1}, \ldots, \bm{p}_{T}] \in \mathbb{R}^{512 \times T}$.
The pose features are projected through an MLP and fed into the Transformer with a CLS token and learnable temporal position embeddings.
The CLS output $\bm{h} \in \mathbb{R}^{1024}$ is mapped into the teacher embedding space through a linear projection head $H$ and then L2-normalized to obtain $\bm{m}_{i}$.
%Unlike $E_{\mathrm P}$, $E_{\mathrm T}$ and $H$ need no pretraining; joint training optimizes temporal modeling and teacher-space alignment (Sec.~\ref{sec:method:objective}).

%%%%%%%%%%%%%%%%%%%%%%%%%%%%%%%%%%%%%%%%%%%%%%%%%%%%%%%%%%%%%%%%%%%%%%

%\subsection{Video-Mediated Indirect Alignment}
\subsection{Motion--Text Alignment via Video-Mediation}
\label{sec:method:align}

Let $E_{\mathrm M}$ denote the motion encoder, consisting of the pose encoder $E_{\mathrm P}$, temporal encoder $E_{\mathrm T}$, linear projection head $H$, and L2 normalization (Sec.~\ref{sec:method:encoder} and Fig.~\ref{fig: overview} (a)).
For each automatically constructed motion--video pair $(M_{i},V_{i})$~\cite{LAVIMO,2DmotionGPT}, we compute the motion embedding $\bm{m}_{i}{=}E_{\mathrm M}(M_{i})$ and the frozen-teacher video embedding $\bm{v}_{i}{=}f_{\mathrm V}(V_{i})$.
These embeddings are aligned using bidirectional InfoNCE to indirectly align motion with text through video:
\begin{equation}
    \mathcal{L}_{\mathrm{align}}
    = \frac{1}{2}
    \left(
    \mathcal{L}_{\mathrm{InfoNCE}}^{\mathrm{v}\to\mathrm{m}}
    +
    \mathcal{L}_{\mathrm{InfoNCE}}^{\mathrm{m}\to\mathrm{v}}
    \right).
    \label{eq:loss_align}
\end{equation}

{\bf Frozen-Teacher Bank.}
Since $f_{\mathrm V}$ is frozen, its video embeddings can be precomputed and stored in a static bank.
The bank adds negatives sampled from the same dataset as the anchor, excluding its paired positive video.
These negatives expand the motion-to-video InfoNCE negative set without increasing the training batch size or re-encoding videos.
Same-dataset sampling reduces trivial negatives caused by differences between rendered and real videos.

{\bf Test-time Hubness Correction.}
To mitigate hubness (Observation 2), we use Cross-domain Similarity Local Scaling (CSLS)~\cite{CSLS} for motion-to-text retrieval.
For motion $M$ with $\bm{m}=E_{\mathrm M}(M)$ and text embedding $\bm{t}$, we rank texts by $2\cos(\bm{m},\bm{t})-r(\bm{t})$, where $r(\bm{t})$ is the mean cosine similarity to its $k=10$ nearest training motion embeddings.
The query-side term is constant for each query and omitted.
CSLS suits this setting: it mitigates hubness without motion--text annotations, retraining, or embedding changes.

%%%%%%%%%%%%%%%%%%%%%%%%%%%%%%%%%%%%%%%%%%%%%%%%%%%%%%%%%%%%%%%%%%%%%%

\subsection{Kinematic-to-Language Grounding (KLG)}
\label{sec:method:klg}

Since the motion--text alignment described in Sec.~\ref{sec:method:align} leaves body-related spatial attributes poorly grounded in language (Observation 3), KLG introduces kinematics-derived supervision along language-defined semantic axes without motion-specific captions or caption generation.

\vspace*{-3mm}
\paragraph{Kinematic transcription.}
%Each 3D motion $M_{i}$ is described in a single body-fixed frame for the entire sequence: the origin is the pelvis (midpoint of the hips), the vertical axis is the gravity direction, and the heading is perpendicular to the sum of the hip and shoulder lines projected onto the ground.
Each 3D motion $M_{i}$ is expressed in a coordinate frame aligned with the initial body orientation and fixed throughout the sequence.
Body-part coordinates are measured relative to the root at each frame.
$M_{i}$ is transcribed into weights $a_{k}(M_{i})\ge 0$ for $K{=}30$ template phrases indexed by $k\in\{1,\ldots,K\}$:
\begin{itemize}
 \item \textbf{Body parts} (4 body parts $\times$ 6 directions = 24 phrases): ``A person moves the \{left hand, right hand, left foot, right foot\} \{up, down, forward, backward, to the left, to the right\}.''
 The hands and feet are represented by the wrists and ankles, respectively.
 For each phrase, $a_{k}(M_{i})$ sums the positive projections of frame-to-frame pelvis-relative displacements of the specified body part onto the specified direction.
 \item \textbf{Whole-body translation} (4 phrases): ``A person moves \{forward, backward, to the left, to the right\}.'' The same positive-projection sum applies to frame-to-frame horizontal pelvis displacements relative to the initial heading.
 \item \textbf{Whole-body rotation} (2 phrases): ``A person turns to the \{left, right\}.''
 The same direction-wise summation is applied to frame-to-frame yaw changes.
\end{itemize}

For example, if the left wrist moves 1 cm rightward per frame for five intervals and then 2 cm leftward per frame for ten intervals relative to the pelvis in $M_{i}$, $a_{k}(M_{i})$ is 5 cm for ``left hand to the right'' and 20 cm for ``left hand to the left''.
To handle scale differences, each weight is normalized by its mean over 3D training motions, $\hat{a}_{k}(M_{i})=a_{k}(M_{i})/\bar{a}_{k}$.

\vspace*{-3mm}
\paragraph{Spatial contrast pairs.}
The 30 phrases form 15 contrast pairs $(k,k')$, with $k$ indexing left or forward and $k'$ indexing right or backward attributes.
14 pairs contrast left/right attributes, while one pair contrasts forward and backward whole-body translation; all 15 pairs are listed in Appendix~\ref{subsec:KLG_supp}.
We group these pairs into five categories $c$, where $\mathcal{Q}_{c}$ denotes pairs in category $c$: turning (1 pair), arm laterality (6), leg laterality (6), left/right translation (1), and forward/backward translation (1).
%
%Each phrase is embedded once by the frozen VLEM text encoder $f_{\mathrm T}$ into $\bm{e}_{k}$.
To reduce dependence on the ``A person moves'' template, we use an LLM to generate paraphrases of each phrase.
Their embeddings from the frozen VLEM text encoder $f_{\mathrm T}$ are averaged to obtain $\bm{e}_{k}$.
Details are provided in Appendix~\ref{subsec:KLG_supp}.

\vspace*{-3mm}
\paragraph{Attribute targets and semantic axes.}
For each category $c$ with phrase pairs $\mathcal{Q}_{c}$, skeletal kinematics defines a signed attribute score $s_{c}$, and phrase embeddings define a semantic axis $\bm{d}_{c}$,
\begin{equation}
\begin{aligned}
s_{c}(M_{i}) &= \sum_{(k,k')\in\mathcal{Q}_{c}}
\big(\hat{a}_{k}(M_{i})-\hat{a}_{k'}(M_{i})\big),\\
\bm{d}_{c} &= \frac{1}{|\mathcal{Q}_{c}|}
\sum_{(k,k')\in\mathcal{Q}_{c}}
\big(\bm{e}_{k}-\bm{e}_{k'}\big).
\label{semantic_axis}
\end{aligned}
\end{equation}

For example, $s_{{\mathrm arm}}$ measures the relative dominance of left- versus right-hand motions regardless of motion direction.
The corresponding $\bm{d}_{{\mathrm arm}}$ averages the phrase-pair differences in this category to obtain a more stable semantic axis for this distinction.
The sign of $s_{c}$ indicates the dominant attribute in each contrast, whether left/right or forward/backward.
The soft target is
\begin{equation}
y_{i,c}=y_{c}(M_{i})=\sigma\big(\gamma\,s_{c}(M_{i})/\sigma_{c}\big),
\label{eq:soft_target}
\end{equation}
where $\sigma_{c}$ is the standard deviation of $s_{c}$ across all 3D training motion sequences, with each score computed over the full sequence, and $\gamma=2$.
A motion with little evidence for either attribute or balanced evidence for both has $y_{i,c}\approx 0.5$.

\vspace*{-3mm}
\paragraph{Loss.}
For a motion embedding $\bm{m}_{i}$, the attribute logit for category $c$ is $z_{i,c}=\langle\bm{m}_{i},\bm{d}_{c}\rangle/\tau_{z}$, with $\tau_{z}=0.05$.
We leave $\bm{d}_{c}$ unnormalized so that the magnitude of the averaged phrase-pair differences modulates the attribute logit.
Each term is weighted by the target confidence $\kappa_{i,c}=|2y_{i,c}-1|$, which downweights ambiguous attribute targets and becomes zero when $y_{i,c}=0.5$.
For the subset $\mathcal{B}_{\mathrm{3D}}$ of batch samples with 3D skeletons,
\begin{equation}
\begin{aligned}
\mathcal{L}^{c}_{{\mathrm KLG}} &=
\frac{\sum_{i\in\mathcal{B}_{\mathrm{3D}}} \kappa_{i,c}\,\mathrm{BCE}\big(\sigma(z_{i,c}), y_{i,c}\big)}
     {\sum_{i\in\mathcal{B}_{\mathrm{3D}}} \kappa_{i,c}},\\
\mathcal{L}_{{\mathrm KLG}} &= \frac{1}{5}\sum_{c=1}^{5}\mathcal{L}^{c}_{{\mathrm KLG}},
\end{aligned}
\end{equation}
where $\kappa_{i,c}$ is fixed during training because the soft targets $y_{i,c}$ in Eq.~(\ref{eq:soft_target}) are precomputed.

%%%%%%%%%%%%%%%%%%%%%%%%%%%%%%%%%%%%%%%%%%%%%%%%%%%%%%%%%%%%%%%%%%%%%%

\subsection{Joint Training Objective}
\label{sec:method:objective}

The full objective with $\lambda = 0.3$ is:
\begin{equation}
  \mathcal{L} = \mathcal{L}_{{\mathrm align}} + \lambda\,\mathcal{L}_{{\mathrm KLG}},
\end{equation}
%where $\mathcal{L}_{{\mathrm align}}$ includes the Frozen-Teacher Bank negatives.
During this joint training, $\mathcal{L}_{{\mathrm align}}$ is computed from both 2D and 3D motion--video pairs, whereas $\mathcal{L}_{{\mathrm KLG}}$ is computed only from 3D samples in $\mathcal{B}_{\mathrm{3D}}$ because KLG is designed for 3D motions.
Thus, 2D samples contribute gradients only through $\mathcal{L}_{{\mathrm align}}$.
After the pose encoder $E_{\mathrm P}$ is pretrained as described in Sec.~\ref{sec:method:encoder}, joint training with motion--video alignment and KLG updates only the temporal encoder $E_{\mathrm T}$ and the projection head $H$, while $E_{\mathrm P}$ and the VLEM remain frozen.

% ============================================================

\section{Experiments}
\label{sec:exp}

%Additional experimental details, complete quantitative results, and qualitative analyses are provided in the Appendix~\ref{sec:add_exp_result_supp}.

\subsection{Setup}
\label{subsec:setup}

{\bf Baselines.}
Unlike \ourmethod, which requires no motion--text supervision and supports few-shot adaptation, all baselines are fully supervised with motion--text pairs: Guo et al.~\cite{HumanML3D}, TMR~\cite{TMR}, MoPatches~\cite{MoPatches}, SGAR~\cite{SGAR}, TEMOS~\cite{TEMOS}, MotionCLIP~\cite{MotionCLIP}, and LAVIMO~\cite{LAVIMO}. These baselines are compared with \ourmethod in Tables~\ref{tab:zeroshot_retrieval}, \ref{tab:permo}, and \ref{tab:indomain_retrieval}.

%\paragraph{Training data.}
{\bf Training data.}
\ourmethod is trained without paired motion--text annotations, except for supervised fine-tuning.
\textbf{HumanML3D}~\cite{HumanML3D} (23,384 motions) and \textbf{SnapMoGen}~\cite{SnapMoGen_T2M} (34,748 motions) provide 3D motion sequences.
Rendering each motion forms a motion--video pair.
From \textbf{Motion-X}~\cite{Motion-X, Motion-x++}, only real videos and their estimated motions (32,726 pairs) are selected.
This selection tests robustness to noisy motion estimates and excludes HumanML3D samples to avoid training--test overlap.
For \textbf{NTU RGB+D 120}~\cite{NTU} (108,756 videos), videos are paired with detected 2D keypoint sequences to test support for 2D motion representations.
These datasets provide 199,614 motion--video pairs with rendered or real videos and 2D or 3D motions.
Official training splits are used for HumanML3D and SnapMoGen.
For Motion-X, a fixed random split with disjoint train and test sets is used because its official split includes HumanML3D, which is excluded from our Motion-X subset.
All training data are used for Motion Encoder learning, whereas only 3D motions are used for KLG learning.

%\paragraph{Evaluation data.}
{\bf Evaluation data.}
%Zero-shot evaluation uses Motion-X and SnapMoGen for retrieval (Table~\ref{tab:zeroshot_retrieval}) and PerMo-Emotion~\cite{PerMo} from MotionHub~\cite{MotionHub} for emotion classification (Table~\ref{tab:permo}). For each evaluation, the target dataset is entirely excluded from training. For in-domain evaluation, we use the HumanML3D test set (Table~\ref{tab:indomain_retrieval}).
Evaluation uses HumanML3D for in-domain retrieval and body attribute classification (Tables~\ref{tab:prelim_retrieval}, \ref{tab:indomain_retrieval}--\ref{tab:ablation}, \ref{tab:klg_direction}, \ref{tab:klg_ablation}, \ref{tab:data_ratio}, and~\ref{tab:video_motion_retrieval}), Motion-X (Tables~\ref{tab:zeroshot_retrieval} and~\ref{tab:2d_retrieval}) and SnapMoGen (Tables~\ref{tab:zeroshot_retrieval}, \ref{tab:ablation}, and~\ref{tab:backbone_analysis}; Fig.~\ref{fig: scaling}(b)) for cross-dataset zero-shot retrieval, and PerMo-Emotion~\cite{PerMo} from MotionHub~\cite{MotionHub} for zero-shot classification (Table~\ref{tab:permo}).
For cross-dataset zero-shot evaluation, the target dataset is entirely excluded from training.

%\paragraph{Evaluation protocol.}
{\bf Evaluation protocol.}
Following prior work~\cite{TMR,LAVIMO}, we evaluate text-to-motion (T2M) and motion-to-text (M2T) retrieval under the All- and Small-batch protocols, reporting R@$\{1,2,3,5,10\}$ (\%) and median rank (MedR).
Results for All are in the Supp.
Six-class zero-shot emotion classification is evaluated on PerMo-Emotion using accuracy (\%).
For zero-shot evaluation, baselines are evaluated using their released checkpoints to ensure fair comparisons.
For in-domain evaluation, the evaluation protocols vary across the original papers.
Therefore, SGAR and MoPatches are re-evaluated using their released checkpoints, while the remaining baseline results are taken from the LAVIMO paper.

%\paragraph{Implementation Details.}
{\bf Implementation Details.}
We use WeMM-Embedding-9B, with an embedding dimension of 4,096, as the pretrained VLEM.
The pose encoder and temporal encoder, which have 312M parameters in total, are trained for 300k and 10k steps, respectively; see Appendix~\ref{subsec:imple_supp} for details.

%%%%%%%%%%%%%%%%%%%%%%%%%%%%%%%%%%%%%%%%%%%%%%%%%%

\subsection{Zero-Shot Generalization}
\label{subsec:zeroshot}

\begin{table}[t]
\centering
\caption{Comparison with SoTA. Zero-shot retrieval results on Motion-X and SnapMoGen.
H, M, N, and S denote HumanML3D, Motion-X, NTU RGB+D 120, and SnapMoGen, respectively.
Best results are shown in \redbf{red}.}
\label{tab:zeroshot_retrieval}
\vspace*{-2mm}
\scriptsize
\setlength{\tabcolsep}{2.5pt}
\renewcommand{\arraystretch}{1.08}
\resizebox{\columnwidth}{!}{%
\begin{tabular}{@{}ll*{6}{r}@{}}
\toprule
\multirow{2}{*}{Train data}
& \multirow{2}{*}{Methods}
& \multicolumn{3}{c}{T2M}
& \multicolumn{3}{c}{M2T} \\
\cmidrule(lr){3-5}\cmidrule(l){6-8}
& & R@1$\uparrow$ & R@5$\uparrow$ & MedR$\downarrow$
& R@1$\uparrow$ & R@5$\uparrow$ & MedR$\downarrow$ \\
\midrule

\multicolumn{8}{c}{Test data: \textbf{Motion-X}} \\
\midrule
H & Guo
& 15.08 & 46.25 & 6.53
& 13.28 & 42.11 & 6.90 \\
H & TMR
& 17.58 & 48.59 & 6.45
& 17.89 & 46.64 & 6.59 \\
H & MoPatches
& 22.50 & 51.56 & 5.36
& 23.28 & 56.64 & 4.48 \\
H & SGAR
& 22.34 & 56.41 & 4.63
& 25.16 & 58.05 & 4.22 \\
H & Ours
& 30.70 & 61.72 & 3.69
& 27.81 & 62.66 & 3.66 \\
H+N+S & Ours
& \redbf{34.22} & \redbf{66.48} & \redbf{2.98}
& \redbf{32.89} & \redbf{66.88} & \redbf{3.19} \\
\midrule

\multicolumn{8}{c}{Test data: \textbf{SnapMoGen}} \\
\midrule
H & Guo
& 15.73 & 45.20 & 6.60
& 14.76 & 42.99 & 6.97 \\
H & TMR
& 28.77 & 64.16 & 3.43
& 25.33 & 61.15 & 3.90 \\
H & MoPatches
& 42.07 & 78.74 & 1.97
& 44.01 & 80.63 & 1.85 \\
H & SGAR
& 41.06 & 78.94 & 2.06
& 40.01 & 77.58 & 2.12 \\
H & Ours
& 48.38 & 85.92 & 1.61
& 49.74 & 87.11 & 1.52 \\
H+M+N & Ours
& \redbf{52.89} & \redbf{89.02} & \redbf{1.39}
& \redbf{54.22} & \redbf{89.02} & \redbf{1.34} \\
\bottomrule
\end{tabular}%
}
\end{table}

\begin{table}[t]
\centering
%\caption{Comparison with SoTA. Zero-shot six-class classification results on PerMo.}
\caption{Comparison with SoTA for zero-shot
classification.}
\label{tab:permo}
\vspace*{-2mm}
\small
\setlength{\tabcolsep}{5pt}
\renewcommand{\arraystretch}{0.99}
\begin{tabular}{lll}
\toprule
Train data & Method & Acc. (\%) \\
\midrule
H & Guo    & 10.0 \\
H & TMR    & 28.9 \\
H & MoPatches& 31.8 \\
H & SGAR   & 30.1 \\
H & Ours   & 35.3 \\
H+M+N+S & Ours   & \redbf{38.9} \\
\bottomrule
\end{tabular}
\end{table}

\if 0
Table~\ref{tab:zeroshot_retrieval} shows the zero-shot (cross-dataset) motion retrieval results on Motion-X and SnapMoGen.
Table~\ref{tab:permo} reports the zero-shot emotion classification results on PerMo.
Despite being trained without paired motion--text annotations, \ourmethod outperforms all baselines across all metrics.
Expanding the training data (i.e., H+N+S, H+M+N, and H+M+N+S) further boosts performance across all metrics, even when the added motion datasets are heterogeneous.
\fi
Despite using no motion--text annotations, \ourmethod trained only on HumanML3D outperforms all supervised baselines across all metrics on Motion-X and SnapMoGen (Table~\ref{tab:zeroshot_retrieval}).
In T2M R@1, it exceeds the strongest baselines by 8.20 and 6.31 points, respectively.
\ourmethod also outperforms all baselines in zero-shot emotion classification (Table~\ref{tab:permo}).
Adding heterogeneous motion datasets further improves performance across all metrics, demonstrating the benefit of scalable training without motion--text annotations.

%%%%%%%%%%%%%%%%%%%%%%%%%%%%%%%%%%%%%%%%%%%%%%%%%%

\subsection{In-Domain Retrieval}
\label{subsec:in-domain}

In Table~\ref{tab:indomain_retrieval}, all baselines are fully supervised for in-domain (intra-dataset) retrieval.
Since \ourmethod requires no motion--text supervision, it can be trained on multiple motion datasets and outperforms several fully supervised baselines (second-to-last row in Table~\ref{tab:indomain_retrieval}).
Furthermore, \ourmethod fine-tuned with only 5\% of HumanML3D motion--text pairs surpasses several fully supervised baselines, including MoPatches, in R@5 and approaches SGAR in R@5 and MedR (last row).
These results demonstrate the potential of \ourmethod for label-efficient adaptation.

\begin{table}[t]
\centering
\caption{Comparison with SoTA.
In-domain retrieval results.
%on HumanML3D.
}
\label{tab:indomain_retrieval}
\vspace*{-2.5mm}
\scriptsize
\setlength{\tabcolsep}{2.5pt}
\renewcommand{\arraystretch}{1.08}
\resizebox{\columnwidth}{!}{%
\begin{tabular}{@{}ll*{6}{r}@{}}
\toprule
\multicolumn{2}{l}{Test data: HumanML3D}
& \multicolumn{3}{c}{T2M}
& \multicolumn{3}{c}{M2T} \\
\cmidrule(lr){3-5}\cmidrule(l){6-8}
Train data & Methods & R@1$\uparrow$ & R@5$\uparrow$ & MedR$\downarrow$
& R@1$\uparrow$ & R@5$\uparrow$ & MedR$\downarrow$ \\
\midrule
H & TEMOS~\cite{TEMOS}
& 40.49 & 70.96 & 2.33
& 39.96 & 72.40 & 2.33 \\
H & Guo
& 52.48 & 89.86 & 1.39
& 52.00 & 89.87 & 1.38 \\
H & MotionCLIP
& 46.24 & 80.47 & 1.88
& 44.76 & 77.83 & 2.03 \\
H & TMR
& 67.16 & 91.43 & 1.04
& 67.97 & 91.70 & 1.03 \\
H & MoPatches
& \underline{73.08} & 93.61 & \redbf{1.00}
& \underline{72.83} & 93.86 & \redbf{1.00} \\
H & LAVIMO
& 68.58 & 88.77 & \underline{1.01}
& 68.64 & 88.76 & \underline{1.01} \\
H & SGAR
& \redbf{75.39} & \redbf{95.69} & \redbf{1.00}
& \redbf{76.00} & \redbf{95.55} & \redbf{1.00} \\
H+M+N+S & Ours
& 51.28 & 86.02 & 1.45
& 51.73 & 87.41 & 1.42 \\
H+M+N+S & Ours + 5\% M–T FT
& 67.18 & \underline{94.02} & \underline{1.01}
& 67.88 & \underline{94.48} &  \underline{1.01} \\

\bottomrule
\end{tabular}%
}
\end{table}

%%%%%%%%%%%%%%%%%%%%%%%%%%%%%%%%%%%%%%%%%%%%%%%%%%

\subsection{Comparison with Pseudo-Caption Supervision}
\label{subsec:simple_baseline}

Although \ourmethod learns from motion--video pairs through video-mediated indirect alignment (Sec.~\ref{sec:method:align}), a straightforward alternative is direct motion--text alignment, as in standard MoLEMs~\cite{TMR,MoPatches,SGAR}.
For this alternative, we use a VLM to generate pseudo-captions from the same HumanML3D videos used to train \ourmethod.
These pseudo-captions are paired with the corresponding motions for direct motion--text alignment (see Appendix~\ref{subsec:simple_baseline_supp} for details).

%The pseudo-caption-supervised alternative substantially underperforms \ourmethod (Table~\ref{tab:pseudo_caption}), possibly because VLMs struggle to capture fine-grained human motion information~\cite{Locomotion,MotionBench}, resulting in inadequate pseudo-captions.
\ourmethod outperforms the pseudo-caption-supervised alternative by 12.80 and 12.52 R@1 points in T2M and M2T, respectively (Table~\ref{tab:pseudo_caption}).
One possible reason is that VLM-generated captions may omit fine-grained motion details, consistent with reported VLM limitations~\cite{Locomotion,MotionBench}.

\begin{table}[t]
\centering
\caption{Comparison with pseudo-caption supervision.
%on HumanML3D.
}
\label{tab:pseudo_caption}
\vspace*{-2.5mm}
\scriptsize
\setlength{\tabcolsep}{2.5pt}
\renewcommand{\arraystretch}{1.08}
\resizebox{\columnwidth}{!}{%
\begin{tabular}{@{}ll*{6}{r}@{}}
\toprule
\multicolumn{2}{l}{Test data: HumanML3D}
& \multicolumn{3}{c}{T2M}
& \multicolumn{3}{c}{M2T} \\
\cmidrule(lr){3-5}\cmidrule(l){6-8}
Train data& Methods & R@1$\uparrow$ & R@5$\uparrow$ & MedR$\downarrow$
& R@1$\uparrow$ & R@5$\uparrow$ & MedR$\downarrow$ \\
\midrule
H & Pseudo-caption
& 35.47 & 70.05 & 2.69
& 36.20 & 71.60 & 2.54 \\
H & Ours
& \redbf{48.27} & \redbf{84.24} & \redbf{1.64}
& \redbf{48.72} & \redbf{85.42} & \redbf{1.58} \\
\bottomrule
\end{tabular}%
}
\vspace*{-2mm}
\end{table}

%%%%%%%%%%%%%%%%%%%%%%%%%%%%%%%%%%%%%%%%%%%%%%%%%%

\subsection{Component Ablation Study}
\label{subsec:ablation}

%Table~\ref{tab:ablation} shows ablation results. ``Ours (Base)'' is trained solely with the contrastive loss in Eq.~(\ref{eq:loss_align}).
Table~\ref{tab:ablation} evaluates the components added to Ours (Base), which is trained solely with the contrastive loss in Eq.~(\ref{eq:loss_align}).
This is the same base configuration as in Sec.~\ref{sec:prelim}, with different training data specified in the table caption.
The Frozen-Teacher Bank and CSLS mainly improve M2T retrieval, increasing R@1 from 43.45\% to 48.38\%.
KLG further improves T2M and M2T R@1 by 3.86 and 3.35 points, respectively.
These results support the complementary roles of hubness mitigation and kinematic grounding in retrieval.

As in Sec.~\ref{sec:prelim}, we also compute the skewness of top-10 occurrence counts in motion-to-text retrieval.
It drops from 4.21 (Ours (Base)) to 3.31 (+Frozen-Teacher Bank) and 2.47 (+CSLS), confirming that they mitigate hubness.

To test generalization, we compare Ours (Base) with Ours on SnapMoGen in zero-shot retrieval (Table~\ref{tab:ablation}).
Ours raises R@1 from 48.89\% to 52.89\% (T2M) and from 50.75\% to 54.22\% (M2T).
These gains show the combined components boost retrieval on an unseen dataset.

\begin{table}[t]
\centering
\caption{Ablation.
%Ours (Base) uses only Motion--Video alignment.
Training uses H+M+N+S for HumanML3D (in-domain) and H+M+N for SnapMoGen (zero-shot).}
\vspace*{-2mm}
\label{tab:ablation}
\scriptsize
\setlength{\tabcolsep}{2.5pt}
\renewcommand{\arraystretch}{1.08}
\resizebox{\columnwidth}{!}{%
\begin{tabular}{@{}ll*{6}{r}@{}}
\toprule
\multirow{2}{*}{Test dataset}
& \multirow{2}{*}{Methods}
& \multicolumn{3}{c}{T2M}
& \multicolumn{3}{c}{M2T} \\
\cmidrule(lr){3-5}\cmidrule(l){6-8}
& & R@1$\uparrow$ & R@5$\uparrow$ & MedR$\downarrow$
& R@1$\uparrow$ & R@5$\uparrow$ & MedR$\downarrow$ \\
\midrule

\multirow{4}{*}{HumanML3D}
& Ours (Base)
& 47.49 & 84.35 & 1.62
& 43.45 & 78.70 & 1.94 \\

& + Teacher Bank
& 47.42 & 84.79 & 1.64
& 45.62 & 81.48 & 1.77 \\

& + CSLS
& 47.42 & 84.79 & 1.64
& 48.38 & 85.36 & 1.59 \\

& + KLG (Ours)
& \redbf{51.28} & \redbf{86.02} & \redbf{1.45}
& \redbf{51.73} & \redbf{87.41} & \redbf{1.42} \\

\midrule

\multirow{2}{*}{SnapMoGen}
& Ours (Base)
& 48.89 & 85.84 & 1.60
& 50.75 & 86.45 & 1.53 \\

& Ours
& \redbf{52.89} & \redbf{89.02} & \redbf{1.39}
& \redbf{54.22} & \redbf{89.02} & \redbf{1.34} \\

\bottomrule
\end{tabular}%
}
\end{table}

%%%%%%%%%%%%%%%%%%%%%%%%%%%%%%%%%%%%%%%%%%%%%%%%%%

\subsection{Comparison with Motion--Text Supervision}
\label{sec:backbone_analysis}

To evaluate the effectiveness of video-mediated alignment and the proposed components, we compare \ourmethod with standard motion--text contrastive learning using the same HumanML3D motions and pretrained WeMM text encoder (Table~\ref{tab:backbone_analysis}).
The three supervised models use HumanML3D motion--text pairs with frozen, LoRA-adapted, or last-two-layer fine-tuned text encoders.
Despite using no motion--text supervision, Ours (Base), trained solely with Eq.~(\ref{eq:loss_align}), outperforms all supervised models across all T2M metrics and remains competitive on M2T.
KLG and the other proposed components further improve retrieval, allowing Ours to surpass all supervised models across all metrics.

\begin{table}[t]
\centering
\caption{Comparison with motion--text-supervised models in zero-shot retrieval on SnapMoGen.
}
\label{tab:backbone_analysis}
\vspace*{-2mm}
\scriptsize
\setlength{\tabcolsep}{2.5pt}
\renewcommand{\arraystretch}{1.08}
\resizebox{\columnwidth}{!}{%
\begin{tabular}{@{}l*{6}{r}@{}}
\toprule
\multirow{2}{*}{Methods}
& \multicolumn{3}{c}{T2M}
& \multicolumn{3}{c}{M2T} \\
\cmidrule(lr){2-4}\cmidrule(l){5-7}
& R@1$\uparrow$ & R@5$\uparrow$ & MedR$\downarrow$
& R@1$\uparrow$ & R@5$\uparrow$ & MedR$\downarrow$ \\
\midrule
Last 2 Layers FT
& 36.12 & 73.29 & 2.50
& 37.16 & 74.75 & 2.38 \\
LoRA
& 43.67 & 81.44 & 1.90
& 45.88 & 82.57 & 1.75 \\
Frozen
& 40.04 & 77.51 & 2.20
& 44.57 & 81.92 & 1.89 \\
Ours (Base)
& 45.03 & 83.16 & 1.79
& 45.15& 82.40 & 1.79 \\

Ours
& \redbf{48.38} & \redbf{85.92} & \redbf{1.61}
& \redbf{49.74} & \redbf{87.11} & \redbf{1.52} \\
\bottomrule
\end{tabular}%
}
\end{table}

%%%%%%%%%%%%%%%%%%%%%%%%%%%%%%%%%%%%%%%%%%%%%%%%%%

%\subsection{Zero-shot Body-Related Spatial Attribute Classification}
\subsection{Zero-shot Body Attribute Classification}
\label{sec:Zero-shot_directional}

To evaluate whether KLG addresses the grounding limitations identified in Observation 3 (Sec.~\ref{sec:prelim}), we perform binary zero-shot classification of body-related spatial attributes using the text prompts ``left'' vs. ``right'' and ``forward'' vs. ``backward,'' following the same protocol as in Sec.~\ref{sec:prelim}.

In Table~\ref{tab:klg_direction}, Ours (Base) performs close to chance level on both tasks.
Introducing KLG improves classification accuracy, from 56.9\% to 70.5\% for forward/backward and from 46.6\% to 69.0\% for left/right.
Incorporating additional motion datasets further improves accuracy to 77.2\% and 70.8\%.
%These results suggest that KLG improves the language grounding of body-related spatial attributes, particularly the left/right distinctions that are poorly grounded in Observation 3.
These results suggest that KLG improves the language grounding of body-related spatial attributes.
KLG also improves sentence-level left/right matching accuracy from 47.8\% to 71.7\% for T2M and from 48.4\% to 71.3\% for M2T (Appendix~\ref{sec:effect_klg_supp}).

\begin{table}[t]
\centering
\caption{Zero-shot body-related spatial attribute classification accuracy (\%).}
\label{tab:klg_direction}
\vspace*{-2mm}
\small
\setlength{\tabcolsep}{6pt}
\renewcommand{\arraystretch}{1.08}
\begin{tabular}{@{}llcc@{}}
\toprule
Methods & Train data& Forward/Backward & Left/Right \\
\midrule
Teacher & -      & 52.8 & 47.4 \\
Ours (Base) & H & 56.9 & 46.6 \\
Ours &H  & 70.5 & 69.0 \\
Ours &H+M+N+S
                     & \redbf{77.2} & \redbf{70.8} \\
\bottomrule
\end{tabular}
\end{table}

%%%%%%%%%%%%%%%%%%%%%%%%%%%%%%%%%%%%%%%%%%%%%%%%%%

\subsection{KLG vs. Auxiliary Classification}
\label{sec:ablation_klg}

To examine the effectiveness of KLG, we compare it with auxiliary classification using binarized kinematics-derived targets.
These targets supervise five independent binary classification heads attached to the motion encoder output, one for each KLG attribute category.
Each head distinguishes the two opposing attributes within its category.

As shown in Table~\ref{tab:klg_ablation}, KLG outperforms auxiliary classification across all retrieval metrics.
In particular, KLG improves T2M and M2T R@1 by 3.38 and 1.62 percentage points, respectively.
Unlike independent classification heads, KLG directly aligns motion embeddings with semantic axes defined in the pretrained text embedding space.
These results suggest that direct grounding along language-defined semantic axes is more effective for motion--text retrieval than auxiliary attribute classification.

\begin{table}[t]
\centering
\caption{Comparison of KLG with independent auxiliary classification heads using binarized kinematics-derived targets for in-domain retrieval on HumanML3D.
}
\label{tab:klg_ablation}
\vspace*{-2mm}
\scriptsize
\setlength{\tabcolsep}{2.5pt}
\renewcommand{\arraystretch}{1.08}
\resizebox{\columnwidth}{!}{%
\begin{tabular}{@{}l*{6}{r}@{}}
\toprule
\multirow{2}{*}{Methods}
& \multicolumn{3}{c}{T2M}
& \multicolumn{3}{c}{M2T} \\
\cmidrule(lr){2-4}\cmidrule(l){5-7}
& R@1$\uparrow$ & R@5$\uparrow$ & MedR$\downarrow$
& R@1$\uparrow$ & R@5$\uparrow$ & MedR$\downarrow$ \\
\midrule
Auxiliary classification
& 47.90 & 84.12 & 1.65
& 50.11 & 85.99 & 1.54 \\
Ours
& \redbf{51.28} & \redbf{86.02} & \redbf{1.45}
& \redbf{51.73} & \redbf{87.41} & \redbf{1.42} \\
\bottomrule
\end{tabular}%
}
\end{table}

%%%%%%%%%%%%%%%%%%%%%%%%%%%%%%%%%%%%%%%%%%%%%%%%%%

\subsection{Scaling with Additional Motion Data}
\label{sec:scaling}

\ourmethod can jointly handle 2D and 3D motion data.
Furthermore, since it requires no motion--text pairs for training, it can leverage heterogeneous motion datasets without requiring consistent captioning styles across datasets.
To evaluate this scalability, we investigate how retrieval performance changes as additional training datasets are progressively incorporated.
Specifically, we evaluate in-domain performance on HumanML3D and zero-shot generalization on SnapMoGen.

\begin{figure}[t]
  \begin{center}
    \includegraphics[width=\columnwidth]{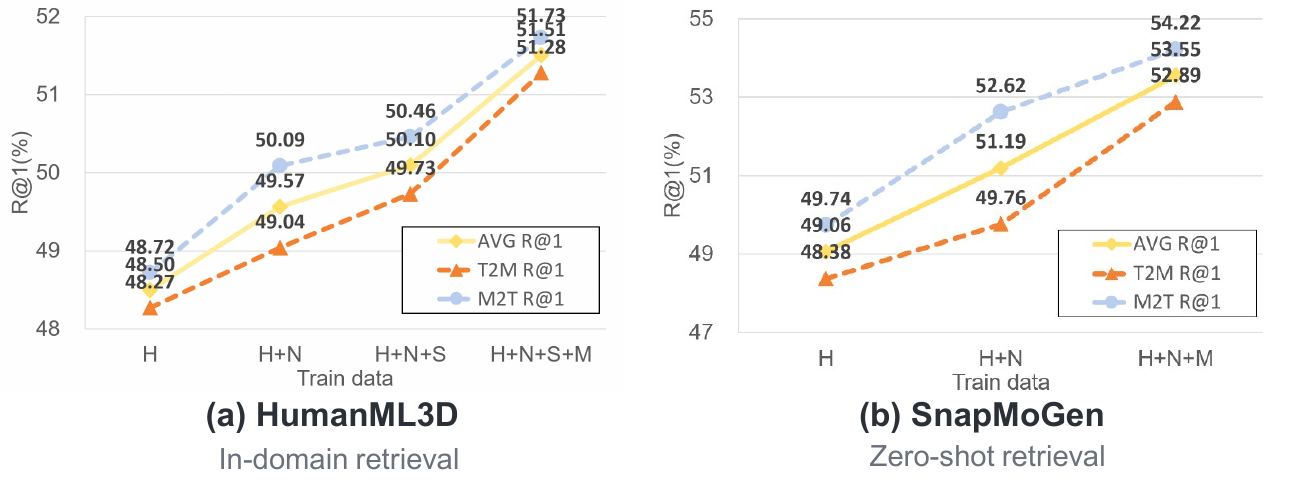}
  \end{center}
  \vspace{-5mm}
  \caption{\textbf{Scaling performance with additional motion datasets.}
  (a) In-domain retrieval on HumanML3D and (b) zero-shot retrieval on SnapMoGen.
  %We report T2M, M2T, and their mean R@1 (\%).
  }
  \label{fig: scaling}
  %\vspace*{-2mm}
\end{figure}

As shown in Fig.~\ref{fig: scaling}, the average R@1 across text-to-motion (T2M) and motion-to-text (M2T) retrieval improves as additional datasets are incorporated.
%In particular, incorporating NTU RGB+D 120, which we use as a source of 2D motion data, improves performance by 1.47 and 3.21 percentage points on HumanML3D and SnapMoGen, respectively. 
These results suggest that \ourmethod effectively leverages heterogeneous motion data to improve both in-domain retrieval performance and zero-shot generalization without requiring additional motion--text annotations.

%%%%%%%%%%%%%%%%%%%%%%%%%%%%%%%%%%%%%%%%%%%%%%%%%%

\subsection{Zero-Shot Retrieval with 2D Motion Inputs}
\label{sec:zeroshot_2d}

To evaluate the effectiveness of our unified 2D--3D motion representation, we conduct zero-shot retrieval on Motion-X using 2D keypoints extracted from real videos with ViTPose.

As shown in Table~\ref{tab:2d_retrieval}, 2D inputs achieve retrieval performance comparable to 3D inputs in both T2M and M2T, even surpassing 3D inputs in M2T R@1.
These results demonstrate that \ourmethod maintains strong zero-shot motion--language alignment using 2D keypoints estimated from real-world videos.

\begin{table}[t]
\centering
\caption{Zero-shot retrieval results on Motion-X using 2D and 3D motion inputs.}
\label{tab:2d_retrieval}
%\vspace*{-2mm}
\scriptsize
\setlength{\tabcolsep}{2.5pt}
\renewcommand{\arraystretch}{1.08}
\resizebox{\columnwidth}{!}{%
\begin{tabular}{@{}ll*{6}{r}@{}}
\toprule
\multirow{2}{*}{Train data}
& \multirow{2}{*}{Input}
& \multicolumn{3}{c}{T2M}
& \multicolumn{3}{c}{M2T} \\
\cmidrule(lr){3-5}\cmidrule(l){6-8}
& & R@1$\uparrow$ & R@5$\uparrow$ & MedR$\downarrow$
& R@1$\uparrow$ & R@5$\uparrow$ & MedR$\downarrow$ \\
\midrule
H & 3D
& \redbf{30.70} & \redbf{61.72} & \redbf{3.69}
& 27.81 & \redbf{62.66} & \redbf{3.66} \\
H & 2D
& 29.38 & 59.92 & 3.71
& \redbf{28.12} & 58.67 & 4.08 \\
\midrule

H+N+S & 3D
& \redbf{34.22} & 66.48 & \redbf{2.98}
& 32.89 & 66.88 & 3.19 \\
H+N+S & 2D
& 33.52 & \redbf{67.42} & 2.99
& \redbf{34.92} & \redbf{67.89} & \redbf{2.86} \\

\bottomrule
\end{tabular}%
}
\end{table}

%%%%%%%%%%%%%%%%%%%%%%%%%%%%%%%%%%%%%%%%%%%%%%%%%%

\subsection{Fine-Tuning with Varying Training Data Sizes}
\label{sec:few_shot_ft}

To evaluate label-efficient adaptation, \ourmethod is fine-tuned with varying proportions of HumanML3D motion--text pairs.
Fine-tuning is performed for only 200 steps.
Training details are provided in Appendix~\ref{sec:few_shot_ft_supp}.

As shown in Table~\ref{tab:data_ratio}, using only 5\% of the training pairs, \ourmethod approaches fully supervised SGAR in R@5 for both T2M and M2T retrieval.
With 25\% of the pairs, \ourmethod surpasses SGAR in R@5 in both directions and matches its MedR.
At 0.1\%, fine-tuning decreases R@1 in both retrieval directions relative to no fine-tuning, whereas using 1\% or more improves overall performance.
Although R@1 remains below SGAR, these results demonstrate the potential of motion representations pretrained without motion--text supervision for label-efficient adaptation.

\begin{table}[t]
\centering
\caption{Label-efficient adaptation of VMLA pretrained without motion--text supervision: in-domain retrieval on HumanML3D with varying proportions of motion--text pairs for fine-tuning.}
\label{tab:data_ratio}
\vspace*{-2mm}
\scriptsize
\setlength{\tabcolsep}{2.5pt}
\renewcommand{\arraystretch}{1.08}
\resizebox{\columnwidth}{!}{%
\begin{tabular}{@{}l*{6}{r}@{}}
\toprule
\multirow{2}{*}{Train data}
& \multicolumn{3}{c}{T2M}
& \multicolumn{3}{c}{M2T} \\
\cmidrule(lr){2-4}\cmidrule(l){5-7}
& R@1$\uparrow$ & R@5$\uparrow$ & MedR$\downarrow$
& R@1$\uparrow$ & R@5$\uparrow$ & MedR$\downarrow$ \\
\midrule
0\%   & 51.28 & 86.02 & 1.45 & 51.73 & 87.41 & 1.42 \\
0.1\%
& 48.84 & 87.36 & 1.62
& 47.31 & 83.96 & 1.68 \\
1\%
& 59.01 & 92.36 & 1.15
& 59.81 & 92.43 & 1.14 \\
5\%
& 67.18 & 94.02 & \underline{1.01}
& 67.88 & 94.48 & \underline{1.01} \\
%10\%
%& 69.46 & 95.37 & \underline{1.01}
%& 70.05 & 95.83 & \underline{1.01} \\
25\%
& 72.58 & \underline{95.89} & \redbf{1.00}
& 72.86 & \underline{96.62} & \redbf{1.00} \\
50\%
& \underline{74.09} & \redbf{96.35} & \redbf{1.00}
& \underline{75.25} & \redbf{97.51} & \redbf{1.00} \\
\midrule
SGAR
& \redbf{75.39} & 95.69 & \redbf{1.00}
& \redbf{76.00} & 95.55 & \redbf{1.00} \\

\bottomrule
\end{tabular}%
}
\end{table}

%%%%%%%%%%%%%%%%%%%%%%%%%%%%%%%%%%%%%%%%%%%%%%%%%%

\subsection{Motion-Video Correspondence via Retrieval}
\label{sec:motion_video_retrieval}

To assess our motion--video alignment for video-mediated knowledge transfer, we evaluate video-to-motion (V2M) and motion-to-video (M2V) retrieval on HumanML3D.
Unlike motion--text pairs, motion--video pairs can be automatically constructed by rendering motions or estimating skeletal motions from videos without requiring text annotations.

As shown in Table~\ref{tab:video_motion_retrieval}, \ourmethod achieves R@1 scores of 95.19\% for V2M and 93.64\% for M2V, with R@5 exceeding 99.9\% in both directions.
These results demonstrate strong instance-level alignment between motion and video embeddings.
Together with the motion--text retrieval results, this supports the effectiveness of video-mediated knowledge transfer without paired motion--text supervision.

\begin{table}[t]
\centering
\caption{Video-to-motion (V2M) and motion-to-video (M2V) retrieval results on HumanML3D.}
\label{tab:video_motion_retrieval}
\vspace*{-2mm}
\scriptsize
\setlength{\tabcolsep}{2.5pt}
\renewcommand{\arraystretch}{1.08}
\resizebox{\columnwidth}{!}{%
\begin{tabular}{@{}l*{6}{r}@{}}
\toprule
\multirow{2}{*}{Training data}
& \multicolumn{3}{c}{V2M}
& \multicolumn{3}{c}{M2V} \\
\cmidrule(lr){2-4}\cmidrule(l){5-7}
& R@1$\uparrow$ & R@5$\uparrow$ & MedR$\downarrow$
& R@1$\uparrow$ & R@5$\uparrow$ & MedR$\downarrow$ \\
\midrule
H+M+N+S
& 95.19 & 99.91 & 1.0
& 93.64 & 99.93 & 1.0 \\
\bottomrule
\end{tabular}%
}
\end{table}

%%%%%%%%%%%%%%%%%%%%%%%%%%%%%%%%%%%%%%%%%%%%%%%%%%

\section{Concluding Remarks}
\label{sec:conclusion}

We proposed \ourmethod, which transfers knowledge from frozen VLEMs through motion--video pairs without paired motion--text annotations.
KLG further grounds body-related spatial attributes in language using skeletal kinematics.
\ourmethod outperforms fully supervised MoLEMs on three zero-shot benchmarks and supports heterogeneous 2D and 3D motion data.
\ourmethod fine-tuned with only 5\% of motion--text pairs surpasses several fully supervised models on selected in-domain retrieval metrics.

However, \ourmethod still lags behind SoTA fully supervised methods in in-domain retrieval.
Future work aims to examine VLEM limitations and explore image--pose alignment, given the value of single-frame pose information~\cite{Fine_grained_motionunderstanding}.

%%%%%%%%%%%%%%%%%%%%%%%%%%%%%%%%%%%%%%%%%%%%%%%%%%%%%%%%%%%%%%%%%%%%%%

\section*{LLM Usage Statement}
ChatGPT was used for English proofreading and editing.
Claude was used for coding assistance.
Qwen3-32B was used to generate paraphrases of kinematic phrases for KLG (Sec.~\ref{sec:method:klg}), and Qwen3-VL-32B was used to generate pseudo-captions for the comparison in Sec.~\ref{subsec:simple_baseline}.

%%%%%%%%%%%%%%%%%%%%%%%%%%%%%%%%%%%%%%%%%%%%%%%%%%%%%%%%%%%%%%%%%%%%%%

{
    \small
    \bibliographystyle{ieeenat_fullname}
    \bibliography{main}
}

\ifwithsupp
    \clearpage
    \clearpage

\setcounter{section}{0}
\setcounter{subsection}{0}
\setcounter{figure}{0}
\setcounter{table}{0}
\setcounter{equation}{0}

% Display numbering
\renewcommand{\thesection}{\Alph{section}}
\renewcommand{\thefigure}{S\arabic{figure}}
\renewcommand{\thetable}{S\arabic{table}}
\renewcommand{\theequation}{S\arabic{equation}}

% Unique hyperlink anchors
\renewcommand{\theHsection}{supp.\arabic{section}}
\renewcommand{\theHsubsection}{\theHsection.\arabic{subsection}}
\renewcommand{\theHsubsubsection}{\theHsubsection.\arabic{subsubsection}}
\renewcommand{\theHfigure}{supp.\arabic{figure}}
\renewcommand{\theHtable}{supp.\arabic{table}}
\renewcommand{\theHequation}{supp.\arabic{equation}}
\section*{Supplementary Material}

This supplementary material provides additional implementation details (\cref{sec:method_supp,subsec:imple_supp}), experimental settings (\cref{subsec:setting_supp,subsec:simple_baseline_supp,sec:backbone_analysis_supp,sec:few_shot_ft_supp}), quantitative results (\cref{sec:prelim_supp,sec:add_exp_result_supp}), and qualitative analyses (\cref{sec:zeroshot_retrieval_supp,sec:indomain_retrieval_supp,sec:effect_klg_supp}) that complement the main paper.

%%%%%%%%%%%%%%%%%%%%%%%%%%%%%%%%%%%%%%%%%%%%%%%%%%%%%%%%%%%%%%%%%%%%%%

\section{Preliminary Observations}
\label{sec:prelim_supp}

To examine the generalizability of the preliminary observations in Sec.~\textcolor{cvprblue}{3} of the main paper, we extend the analysis to an additional dataset (SnapMoGen) and an additional VLEM (Qwen3-VL-Embedding-8B), beyond HumanML3D and WeMM-Embedding-9B.
For each VLEM, we train separate motion students on HumanML3D and SnapMoGen.
Each student is evaluated on the test split of its training dataset.

\paragraph{Training configurations.}
Except for the additional dataset (SnapMoGen) and VLEM (Qwen3-VL-Embedding-8B), the experimental settings are identical to those of the preliminary experiments in Sec.~\textcolor{cvprblue}{3} of the main paper.
Specifically, the motion student is trained solely with a bidirectional InfoNCE loss on Motion--Video pairs, without the Frozen-Teacher Bank or KLG. CSLS is not applied at inference. All other training configurations, including the optimizer and learning rate, are identical to those of the proposed method.

%%%%%%%%%%%%%%%%%%%%%%%%%%%%%%%%%%%%%%%%%%%%%%%%%%

\subsection{Generalizability of Preliminary Observations}
\label{sec:gen_prelim_supp}

\paragraph{Observation 1: The motion student surpasses its video teacher.}
Table~\ref{tab:prelim_retrieval_supp} presents retrieval results on HumanML3D and SnapMoGen using both VLEMs under the Small-batch protocol, extending the results reported in the main paper.

Consistent with the observations in the main paper, the motion student outperforms its video teacher in both retrieval directions across both datasets and VLEMs. These results indicate that the student's advantage over its teacher is not specific to HumanML3D or WeMM-Embedding-9B.

\begin{table}[t]
  \centering
  \setlength{\tabcolsep}{2pt}
  \footnotesize
  \caption{
\textbf{Student vs.\ teacher} on HumanML3D and SnapMoGen
  using WeMM-Embedding-9B and Qwen3-VL-Embedding-8B.
  }
  \begin{tabular}{@{}llcccccc@{}}
    \toprule
    & & \multicolumn{3}{c}{Text$\to$Video/Motion}
        & \multicolumn{3}{c}{Video/Motion$\to$Text} \\
    \cmidrule(lr){3-5}\cmidrule(l){6-8}
    Teacher & Modality
        & R@1 & R@5 & MedR & R@1 & R@5 & MedR \\
    \midrule

    \multicolumn{8}{c}{Test data: \textbf{HumanML3D}} \\

    \midrule
    WeMM & Video
        & 43.34 & 79.54 & 2.00 & 25.07 & 57.50 & 4.20 \\
         & Video+Centering
        & 43.34 & 79.54 & 2.00 & 39.58 & 77.37 & 2.16  \\
         & Motion
        & \redbf{46.03} & \redbf{82.96} & \redbf{1.77} 
        & \redbf{44.96} & \redbf{80.54} & \redbf{1.84} \\
    \midrule
    Qwen3-VL & Video
        & 31.39 & 67.43 & 3.17 & 22.90 & 54.47 & 4.77 \\
             & Video+Centering
        & 31.39 & 67.43 & 3.17 & 29.95 & 68.34 & 3.07 \\
             & Motion
        & \redbf{37.73} & \redbf{73.72} & \redbf{2.41} 
        & \redbf{36.79} & \redbf{75.07} & \redbf{2.32} \\

    \midrule
    \multicolumn{8}{c}{Test data: \textbf{SnapMoGen}} \\
    \midrule
    WeMM & Video
        & 50.29 & 83.76 & 1.55 & 32.38 & 66.05 & 3.03 \\
         & Video+Centering
        & 50.29 & 83.76 & 1.55 & 50.61 & 85.22 & 1.47 \\
         & Motion
        & \redbf{57.61} & \redbf{90.77} & \redbf{1.21}
        & \redbf{54.90} & \redbf{88.92} & \redbf{1.29} \\
    \midrule
    Qwen3-VL & Video
        & 27.68 & 59.63 & 3.95 & 21.64 & 51.82 & 5.29 \\
             & Video+Centering
        & 27.68 & 59.63 & 3.95 & 30.51 & 66.16 & 3.23 \\
             & Motion
        & \redbf{36.40} & \redbf{71.55} & \redbf{2.54}
        & \redbf{39.56} & \redbf{76.93} & \redbf{2.13} \\
    \bottomrule
  \end{tabular}
  \vspace*{-3mm}
  
  \label{tab:prelim_retrieval_supp}
\end{table}

\paragraph{Observation 2: The student rearranges the embedding geometry.}

Table~\ref{tab:geometry} reports the norm of the mean embedding vector, inter-sample cosine similarity, and retrieval hubness skewness (computed under the All protocol) across both datasets and VLEMs. Compared with video embeddings, motion embeddings exhibit lower mean norms and inter-sample cosine similarities, indicating a wider spread of embedding directions. They also show substantially lower skewness, suggesting reduced retrieval hubness.

Furthermore, Table~\ref{tab:prelim_retrieval_supp} reports retrieval results after centering video embeddings using the mean vector computed from the training split (denoted as ``Video+Centering''). Centering is applied only to video queries in Video-to-Text retrieval, followed by L2 normalization. Although centering substantially improves Video-to-Text retrieval performance, it still falls short of Motion-to-Text retrieval performance. These results suggest that the student's advantage is associated with differences in embedding geometry, although mean centering alone does not fully explain the performance gap. Fully understanding the factors underlying this gap remains an important direction for future work.
\begin{table}[t]
\centering
\caption{Geometric properties and retrieval hubness of video and motion embeddings on HumanML3D and SnapMoGen. We report the norm of the mean embedding vector (Mean Norm), mean inter-sample cosine similarity (Cosine Sim.), and skewness of the top-10 occurrence distribution (Skewness).}
\label{tab:geometry}
\small
\setlength{\tabcolsep}{4pt}
\renewcommand{\arraystretch}{1.08}
\resizebox{\columnwidth}{!}{%
\begin{tabular}{lllrrr}
\toprule
Dataset & Teacher & Embedding
& Mean Norm & Cosine Sim. & Skewness \\
\midrule
\multirow{4}{*}{HumanML3D}
& \multirow{2}{*}{WeMM}
& Video  & 0.877 & 0.767 & 9.53 \\
& & Motion & 0.063 & 0.003 & 3.27 \\
\cmidrule(lr){2-6}
& \multirow{2}{*}{Qwen3-VL}
& Video  & 0.784 & 0.613 & 7.96 \\
& & Motion & 0.058 & 0.003 & 4.45 \\
\midrule
\multirow{4}{*}{SnapMoGen}
& \multirow{2}{*}{WeMM}
& Video  & 0.884 & 0.780 & 20.88 \\
& & Motion & 0.258 & 0.067 & 3.51 \\
\cmidrule(lr){2-6}
& \multirow{2}{*}{Qwen3-VL}
& Video  & 0.801 & 0.640 & 12.18 \\
& & Motion & 0.248 & 0.062 & 3.51 \\
\bottomrule
\end{tabular}%
}
\vspace*{-2mm}
\end{table}

%\paragraph{Observation 3: Body-related spatial attributes are not reliably grounded in language.} Table~\ref{tab:direction_analysis} reports linear probing and zero-shot directional classification results across both datasets and VLEMs, following the evaluation protocol in the main paper. Although linear probing reveals that some directional information is encoded in the representations, zero-shot classification remains close to chance level, particularly for left/right discrimination. These results suggest that directional information is not reliably aligned with its linguistic meaning, even when it is linearly decodable from the embeddings. This further motivates KLG, which explicitly grounds directional attributes in the language embedding space using supervision derived from skeletal kinematics.
\paragraph{Observation 3: Body-related spatial attributes are not reliably grounded in language.}
Table~\ref{tab:direction_analysis} reports linear probing and zero-shot classification of body-related spatial attributes across both datasets and VLEMs, following the evaluation protocol in the main paper.
Linear probing reveals that some attribute information is encoded in the representations, whereas zero-shot classification remains close to chance level, particularly for left/right discrimination.
For example, with Qwen3-VL on HumanML3D, the motion student's forward/backward accuracy is 77.4\% with a linear probe but only 54.6\% in zero-shot classification.
On SnapMoGen, its left/right accuracy similarly drops from 63.4\% to 49.3\%.
These gaps show that the student can preserve attribute information without reliably aligning it with the corresponding language.
This further motivates KLG, which directly grounds body-related spatial attributes along language-defined semantic axes using skeletal kinematics.

Evaluation details are provided below.

{\it Attribute labels.}
A sequence is labeled forward/backward or left/right if its captions contain only one of the opposing terms. Sequences containing both terms are excluded from linear probing and zero-shot classification.
For left/right, we use the mirrored sequences provided by both datasets, whose captions have left and right swapped.
Each sequence is paired with its mirrored counterpart with the opposite label, and the original sequences are balanced across the two classes so that neither the action category nor the mirroring itself predicts the label.

{\it Linear probing.}
We train an $L_2$-regularized logistic regression on the training split and evaluate it on the test split.
The regularization weight is selected by 5-fold cross-validation on the training split.

{\it Zero-shot classification.}
%Each embedding is assigned to the class with the highest similarity to its text embedding, averaged over four prompt templates (\eg, ``a person moves \{left, right\}.'').
For each test embedding, we average its similarity to each class's text embeddings over four prompt templates (\eg, ``a person moves \{left, right\}.'').
We assign the class with the highest average similarity.
Both methods are evaluated using balanced accuracy on the test split.

%Observation 2と同様に，main paperではHumanML3DにおけるWeMM-Embeddingの埋め込み空間でのFine-grained motion attributesに対する分析が主だったので，ここでは，SnapMoGen, HumanML3DにおけるQwen3-VL-EMbedding, WeMM-Embeddingの結果を提供し，議論する．
%表?にmain paperとliner probeとzero-shot classificationの結果を表す．特に，テキストを用いたzero-shot classificationの結果に注目すると，および左方向と右方向の識別のいずれにおいても、両モデル，両データセットでの性能はチャンスレベル付近に留まった．これはmain paperでの観察と一貫しており，提案手法のKLGの必要性を裏付けている．

\begin{table}[t]
\centering
\caption{Linear probing and zero-shot classification accuracy (\%) for body-related spatial attributes on HumanML3D and SnapMoGen. We evaluate left/right (L/R) and forward/backward (F/B) direction recognition using video and motion embeddings.}
\label{tab:direction_analysis}
\small
\setlength{\tabcolsep}{4pt}
\renewcommand{\arraystretch}{1.08}
\resizebox{\columnwidth}{!}{%
\begin{tabular}{lllcccc}
\toprule
& & & \multicolumn{2}{c}{Linear Probe}
& \multicolumn{2}{c}{Zero-shot} \\
\cmidrule(lr){4-5}
\cmidrule(lr){6-7}
Dataset & Teacher & Embedding
& L/R & F/B & L/R & F/B \\
\midrule
\multirow{4}{*}{HumanML3D}
& \multirow{2}{*}{WeMM}
& Video  & 55.9 & 67.7 & 47.4 & 52.8 \\
& & Motion & 56.6 & 68.3 & 46.6 & 56.9 \\
\cmidrule(lr){2-7}
& \multirow{2}{*}{Qwen3-VL}
& Video  & 53.1 & 61.0 & 49.8 & 58.2 \\
& & Motion & 61.2 & 77.4 & 49.2 & 54.6 \\
\midrule
\multirow{4}{*}{SnapMoGen}
& \multirow{2}{*}{WeMM}
& Video  & 60.9 & 54.3 & 47.1 & 49.7 \\
& & Motion & 62.1 & 53.8 & 46.7 & 53.7 \\
\cmidrule(lr){2-7}
& \multirow{2}{*}{Qwen3-VL}
& Video  & 56.9 & 51.2 & 44.2 & 53.1 \\
& & Motion & 63.4 & 53.1 & 49.3 & 46.3 \\
\bottomrule
\end{tabular}%
}
\end{table}

\section{Method}
\label{sec:method_supp}

\subsection{Pose Encoder}
\label{subsec:pose_enc_supp}

{\bf 2D poses from rendered videos.}
HumanML3D and SnapMoGen provide only 3D motions.
To pretrain $E_{\mathrm P}$ on real 2D detections for these datasets as well, we extract COCO-format 2D keypoints and confidence scores with ViTPose~\cite{ViTPose} from their rendered videos, which are rendered from three viewpoints per motion; one viewpoint is randomly selected for each clip at every iteration.
For Motion-X and NTU RGB+D 120, 2D keypoints are extracted from the real videos in the same way; for Motion-X, they are used together with the estimated 3D motions.
The 2D keypoints from rendered videos are used only for pretraining $E_{\mathrm P}$, not for training the temporal encoder, which takes the 3D motions of these datasets.
For cross-dataset zero-shot evaluation, the target dataset is also excluded from Pose Encoder pretraining.

{\bf Inputs.}
For each training clip we use up to three kinds of poses:
a real 2D pose $X^{\mathrm{2D}}_t$ with channels $(x,y,c)$,
a 3D pose $X^{\mathrm{3D}}_t$ with channels $(x,y,z)$ after the random rotation,
and its orthographic projection $\Pi(X^{\mathrm{3D}}_t)$, obtained by discarding the $z$ channel.
Because the projection has no detection confidence, the third channel of each keypoint token $j$ of $\Pi(X^{\mathrm{3D}}_t)$ is filled with $\tilde{c}_j \sim \mathcal{N}(\mu_j, \sigma_j^2)$, clipped to $[0, 1.1]$, where $\mu_j$ and $\sigma_j$ are the mean and standard deviation of the real confidence of keypoint $j$ over the training set. The third channel of the root trajectory token is zero-padded as in real 2D poses.
This prevents the encoder from trivially telling projected poses from real ones by a constant confidence value.

{\bf Losses.}
Let $m(\cdot)$ denote random joint masking and $D_{\mathrm P}$ the decoder, which reconstructs all joint tokens from the CLS feature output by $E_{\mathrm P}$ and is shared across the three tasks. Let $\ell(\cdot,\cdot)$ denote the Smooth L1 loss ($\beta = 1$), averaged over all tokens and channels, including unmasked ones.
The three tasks are
\begin{align}
  \mathcal{L}_{\mathrm{2D}} &= \ell\Big(\big[D_{\mathrm P}(E_{\mathrm P}(m(X^{\mathrm{2D}}_t)))\big]_{xy},\ \big[X^{\mathrm{2D}}_t\big]_{xy}\Big), \\
  \mathcal{L}_{\mathrm{3D}} &= \ell\Big(D_{\mathrm P}(E_{\mathrm P}(m(X^{\mathrm{3D}}_t))),\ X^{\mathrm{3D}}_t\Big), \\
  \mathcal{L}_{\mathrm{lift}} &= \ell\Big(D_{\mathrm P}(E_{\mathrm P}(m(\Pi(X^{\mathrm{3D}}_t)))),\ X^{\mathrm{3D}}_t\Big),
\end{align}
where $[\cdot]_{xy}$ selects the first two channels: the confidence $c$ is used only as an input, and real 2D poses have no depth supervision.
The same mask is applied to the three inputs of a training example.
The total loss is the unweighted sum
\begin{equation}
  \mathcal{L}_{\mathrm P} = \mathcal{L}_{\mathrm{2D}} + \mathbb{1}_{\mathrm{3D}} \big(\mathcal{L}_{\mathrm{3D}} + \mathcal{L}_{\mathrm{lift}}\big),
\end{equation}
where $\mathbb{1}_{\mathrm{3D}}$ indicates that 3D motion is available for the clip; clips with only 2D keypoints (\eg, NTU RGB+D 120) contribute $\mathcal{L}_{\mathrm{2D}}$ only.

\subsection{Kinematic-to-Language Grounding (KLG)}
\label{subsec:KLG_supp}

\paragraph{Spatial Contrast Pairs.}
We provide the complete list of the 15 spatial contrast
pairs introduced in Sec.~\textcolor{cvprblue}{4.3} of the main paper.
As shown in Table~\ref{tab:spatial_pairs},
14 pairs contrast left and right attributes,
while the remaining pair contrasts forward and
backward whole-body translation.

\begin{table}[t]
\centering
\small
\caption{Complete list of the 15 spatial contrast pairs in KLG.}
\label{tab:spatial_pairs}
\vspace*{-2mm}
\begin{tabular}{cll}
\toprule
Pair & & Phrase \\
\midrule
1  & $k$  & A person turns to the left. \\
   & $k'$ & A person turns to the right. \\
\midrule
2  & $k$  & A person moves the left hand up. \\
   & $k'$ & A person moves the right hand up. \\
\midrule
3  & $k$  & A person moves the left hand down. \\
   & $k'$ & A person moves the right hand down. \\
\midrule
4  & $k$  & A person moves the left hand forward. \\
   & $k'$ & A person moves the right hand forward. \\
\midrule
5  & $k$  & A person moves the left hand backward. \\
   & $k'$ & A person moves the right hand backward. \\
\midrule
6  & $k$  & A person moves the left hand to the left. \\
   & $k'$ & A person moves the right hand to the right. \\
\midrule
7  & $k$  & A person moves the left hand to the right. \\
   & $k'$ & A person moves the right hand to the left. \\
\midrule
8  & $k$  & A person moves the left foot up. \\
   & $k'$ & A person moves the right foot up. \\
\midrule
9  & $k$  & A person moves the left foot down. \\
   & $k'$ & A person moves the right foot down. \\
\midrule
10 & $k$  & A person moves the left foot forward. \\
   & $k'$ & A person moves the right foot forward. \\
\midrule
11 & $k$  & A person moves the left foot backward. \\
   & $k'$ & A person moves the right foot backward. \\
\midrule
12 & $k$  & A person moves the left foot to the left. \\
   & $k'$ & A person moves the right foot to the right. \\
\midrule
13 & $k$  & A person moves the left foot to the right. \\
   & $k'$ & A person moves the right foot to the left. \\
\midrule
14 & $k$  & A person moves to the left. \\
   & $k'$ & A person moves to the right. \\
\midrule
15 & $k$  & A person moves forward. \\
   & $k'$ & A person moves backward. \\
\bottomrule
\end{tabular}
\vspace*{-2mm}
\end{table}

{\bf Generating paraphrases.}
For each category $c$, semantic axis $\bm{d}_{c}$ is defined by averaging the embedding differences of its spatial contrast pairs.
Each pair is constructed using a template such as ``A person moves ...''.
To reduce dependence on these templates, we generate paraphrases for each pair using an LLM. 
For each of the 15 pairs $(k,k')$, we paraphrase only one side, $k$ (the ``left'' phrase,
or the ``forward'' phrase for the forward/backward pair).
Specifically, we use Qwen3-32B~\cite{qwen3technicalreport} with greedy decoding, no in-context examples, and thinking mode disabled. We generate 15 numbered paraphrases for each pair using the following fixed prompt, where
\texttt{\{motion description\}} is replaced with
the phrase $k$ from the corresponding spatial contrast pair $(k,k')$:

\begin{tcolorbox}[
    colback=gray!5,
    colframe=gray!50,
    title={System Prompt for Motion Paraphrasing},
    fonttitle=\bfseries,
    boxrule=0.5pt,
    arc=1mm,
    left=6pt,
    right=6pt,
    top=5pt,
    bottom=5pt
]
\small
You paraphrase short descriptions of human motion.
Given one sentence, write 15 different English sentences
that describe exactly the same motion of a person.

\smallskip
\textbf{Rules:}
\begin{itemize}
    \setlength{\itemsep}{1pt}
    \setlength{\topsep}{2pt}
    \item Each paraphrase is a single sentence in the third
    person and present tense, ending with a period.
    \item Keep every direction word of the original exactly
    as written (left, right, forward, backward, up, down)
    and do not add any other direction words.
    \item Keep the same body part.
    \item Do not use the verb \textit{move} in any form
    (move, moves, moved, moving, movement); use other verbs.
    \item Vary the verbs, the subject (for example a person,
    someone, a man, a woman) and the sentence structure.
    \item Output only a numbered list (1. ... to 15. ...),
    nothing else.
\end{itemize}
\end{tcolorbox}

\begin{tcolorbox}[
    colback=gray!5,
    colframe=gray!50,
    title={User Prompt for Motion Paraphrasing},
    fonttitle=\bfseries,
    boxrule=0.5pt,
    arc=1mm,
    left=6pt,
    right=6pt,
    top=5pt,
    bottom=5pt
]
\small
\texttt{\{motion description\}}
\end{tcolorbox}
%semantic axis dcは各Spatial contrast pairによって与えられますが，Spatial contrast pairはA person movesというテンプレートで与えられています．このテンプレートへの依存を減らすために，LLMによって各ペアに言いかえを生成します．
%We use Qwen3-32B~\cite{qwen3} with greedy decoding, no in-context examples, and the thinking mode disabled, and ask for 15 numbered paraphrases with the fixed instruction.

The candidates are then filtered by the following rules, in the order they are generated:
\begin{enumerate}
  \item a single sentence of 3--20 words ending with a period;
  \item the same number of occurrences of each of ``left'', ``right'', ``forward'', and
        ``backward'' (as whole words) as in the template;
  \item no ``down'' if the template contains ``up'' and vice versa, and no ``clockwise'';
  \item for the arm and leg categories, at least one word for the body part
        (``hand(s)'', ``arm(s)'', or ``wrist''; ``foot'', ``feet'', or ``leg(s)'');
  \item no form of the verb ``move'', so that the paraphrases do not share the wording of
        the template;
  \item not identical (case-insensitive) to the template or to an already accepted
        paraphrase.
\end{enumerate}
The first seven candidates that pass all rules are kept; if fewer pass, all of them are kept.
No candidate is selected or edited by hand.

The paraphrases of $k'$ are not generated by the LLM.
Instead, every paraphrase of $k$ is mirrored by swapping ``left'' and ``right'' (or
``forward'' and ``backward'') word by word, exactly as $k'$ is obtained from $k$.
Each sentence of $k'$ is thus the mirrored version of a sentence of $k$, and the two sides of
a pair differ only in the direction words, as in the original templates.

%---------------------------------------------------------------

\section{Experiments}
\label{sec:add_exp_result_supp}

\Cref{sec:add_exp_result_supp} provides additional experimental
settings, quantitative results, and qualitative analyses.

\subsection{Setting}
\label{subsec:setting_supp}

\subsubsection{Baselines}
We exclude PST~\cite{PST_Learning} and MotionBind~\cite{MotionBind} from quantitative comparisons as their implementations and pretrained checkpoints are not publicly available, preventing their evaluation on our benchmarks under the same protocol.

\subsubsection{Evaluation Data}
For in-domain retrieval, we use the official HumanML3D test set (4,384 motions).
Prior work~\cite{MoPatches,SGAR} has used BABEL and the original Motion-X splits for zero-shot evaluation. However, these datasets contain motions derived from AMASS, which is also used in HumanML3D. This potential overlap compromises strict zero-shot evaluation.
Therefore, for Motion-X, we use the test set (1,293 motions) of our fixed disjoint split, which excludes HumanML3D samples.
For SnapMoGen, we use the official test set (4,136 motions).
For PerMo-Emotion, we evaluate on both the training and test sets (1,341 motions) of the official split.

\subsubsection{Evaluation Protocol}
We employ two retrieval evaluation protocols: (1) \textbf{All}, which uses the entire test dataset as the retrieval gallery, and (2) \textbf{Small-batch}, which randomly shuffles the test dataset using a fixed seed and partitions it into batches of 32 Motion–Text pairs. Retrieval performance is evaluated on each batch and averaged across all batches. For both protocols, only the first caption and video (index 0) are used when multiple captions or videos are available. The final incomplete batch is discarded.

For six-class zero-shot emotion classification on PerMo-Emotion,
we use the six annotated emotion classes:
Angry, Fearful, Happy, Sad, Strained, and Surprising.
To embed the class labels using the text encoder,
we employ the following template:

\begin{tcolorbox}[
    colback=gray!5,
    colframe=gray!50,
    title={Template for Zero-Shot Emotion Classification},
    fonttitle=\bfseries,
    boxrule=0.5pt,
    arc=1mm,
    left=6pt,
    right=6pt,
    top=5pt,
    bottom=5pt
]
\small
\texttt{The person moves in a way that looks \{emotion\}.}
\end{tcolorbox}
%評価には、以下の2つの検索プロトコルを用いる。(1) **All**：テストデータセット全体を検索データベースとして使用する。(2) **Small-batch**：テストデータセットを固定シードでランダムにシャッフルし、32組のMotion–Textペアからなる小バッチに分割する。各バッチで検索性能を評価し、全バッチの結果を平均する。なお、いずれのプロトコルにおいても、1つのモーションに複数のキャプションが付与されている場合は、インデックス0のキャプションのみを使用する。
%PerMo-Emotionを用いた6クラスゼロショット感情分類の際にはモーションに付与されてるAngry, Fearful, Happy, Sad, Strained, Surprisingクラスを用いる．クラスラベルをテキストエンコーダで埋め込む場合には以下のテンプレートを用いる．

\subsubsection{Implementation Details}
\label{subsec:imple_supp}

\paragraph{Rendering}
Since HumanML3D and SnapMoGen provide no videos, we render each motion as an SMPL-H mesh with pyrender to obtain the teacher's input videos. To reduce the domain gap to real footage, we add a textured ground plane with contact shadows, fixed scene lighting, and SMPLitex~\cite{SMPLitex} body textures. 
Camera azimuth, elevation, and vertical field of view are sampled from ±45°, 0–15°, and 25–34° (35–50 mm equivalent), and the camera distance is set so that the whole body stays in frame.
Each motion is rendered from three viewpoints at 960×540 and its original frame rate.
During Motion--Video alignment training, one of the three video embeddings is randomly selected for each motion at every iteration.

\paragraph{Teacher Embeddings.}
Teacher video embeddings are precomputed using 32 uniformly sampled frames for Qwen3-VL-Embedding-8B and 64 frames for WeMM-Embedding-9B. For both VLEMs, we follow their official instructions for text and video embedding extraction.

\paragraph{Rendering and embedding cost.}
Rendering and teacher embedding are performed only once before training and are not needed at inference.
Rendering runs on six NVIDIA A100 GPUs with eight workers per GPU, each limited to a single CPU thread.
Videos of mirrored motions are obtained by horizontally flipping the rendered videos, without additional rendering.
Rendering HumanML3D and SnapMoGen takes 14.3\,h in total.
Video embeddings are computed on NVIDIA RTX PRO 6000 Blackwell Max-Q Workstation Edition GPUs with WeMM-Embedding-9B using 64 frames per video, bf16 precision, and a batch size of 8.
Embedding all videos of HumanML3D, SnapMoGen, Motion-X, and NTU RGB+D 120, including those of the mirrored motions, takes about 30\,h on four GPUs.

\paragraph{Pose Encoder.}
The Pose Encoder consists of a 5-layer Transformer, and the decoder used for pose reconstruction during Pose Encoder training consists of a 2-layer MLP.
The pose encoder is trained for 300,000 steps using the AdamW optimizer with a batch size of 32. The learning rate is linearly warmed up to $1 \times 10^{-4}$ over the first 1,000 steps, followed by cosine annealing. The training objective is the Smooth L1 reconstruction loss.

\paragraph{Temporal Encoder.}
The Temporal Encoder consists of a 24-layer Transformer initialized with the image encoder of LanguageBind~\cite{LanguageBind_VLM}. The projection head consists of a single linear layer. They are trained for 10,000 steps using the Adam optimizer with a batch size of 256. The learning rate is linearly warmed up to $2 \times 10^{-4}$ over the first 1,000 steps, followed by cosine annealing. The temperature parameter for contrastive learning is set to $\tau = 0.067$.

\paragraph{Frozen-Teacher Bank.}
The teacher bank stores the frozen teacher video embeddings of all training sequences, using one fixed view per sequence for rendered videos.
At each training step, for each dataset in the
mini-batch, we sample 16,384 embeddings of that
dataset from the bank with replacement and append
them to the in-batch negatives of the
motion-to-video contrastive loss.
The bank negatives of an anchor are restricted to its own dataset, with its own sequence masked out, while the in-batch negatives are kept unchanged.
Since the teacher is frozen, the bank never becomes stale and receives no gradients.
The bank is used only for training.

\paragraph{Test-time Hubness Correction.}
At inference, we apply CSLS to motion-to-text retrieval only.
For motion $M$ with $\bm{m}=E_{\mathrm M}(M)$ and text embedding $\bm{t}$, we rank texts by $2\cos(\bm{m},\bm{t})-r(\bm{t})$, where $r(\bm{t})$ is the mean cosine similarity to its $k=10$ nearest training motion embeddings.
The query-side term is constant for each query and omitted.
The reference set consists of 2{,}048 motions, uniformly subsampled from the training split of the target dataset for in-domain evaluation, and from the pooled source-domain training data for zero-shot evaluation.
Neither captions nor test samples are used.

\paragraph{Training Time.}
Training the pose encoder and temporal encoder takes approximately 7 and 5 hours, respectively, using two NVIDIA RTX PRO 6000 Blackwell Max-Q Workstation Edition GPUs.

\paragraph{Inference Time.}
\iffalse
We measure the inference time on a single NVIDIA RTX PRO 6000 Blackwell Max-Q Workstation Edition GPU.
Motion inputs are 3D pose sequences with 143 frames, which is the average length
of the HumanML3D test set ($\approx$7.2\,s at 20\,fps).
Text queries are captions randomly sampled from the HumanML3D test set
(12.9 words on average).
The reported times cover the whole encoding process, from the raw caption string
(including tokenization) or the normalized pose sequence to the L2-normalized embedding,
and exclude data loading.
We report the median over 200 runs for single-sample inference and over 20 runs for batch inference.
Encoding a single text query takes 34.6\,ms, and encoding a single motion takes 10.1\,ms.
With a batch size of 256, the per-sample cost drops to 6.3\,ms for text and 3.7\,ms for motion.
Because gallery embeddings can be pre-computed offline, a text-to-motion query requires only
text encoding plus a similarity search over the gallery, and the search over the
4,384 test motions takes less than 0.1\,ms. A single query is therefore answered in about 35\,ms.
Likewise, a motion-to-text query takes about 10\,ms.
\fi
Inference is measured on a single NVIDIA RTX PRO 6000 Blackwell Max-Q Workstation Edition GPU.
Motion inputs are 143-frame 3D pose sequences (HumanML3D test average; $\approx$7.2\,s at 20\,fps).
Text queries are randomly sampled HumanML3D test captions (12.9 words on average).
Times cover encoding from raw text (including tokenization) or normalized poses to L2-normalized embeddings, excluding data loading.
We report medians over 200 single-sample runs and 20 batch runs.
Single-sample encoding takes 34.6\,ms for text and 10.1\,ms for motion.
At batch size 256, per-sample times are 6.3\,ms and 3.7\,ms, respectively.
Gallery embeddings can be precomputed offline.
Searching 4,384 test motions takes less than 0.1\,ms, giving about 35\,ms per text-to-motion query and 10\,ms per motion-to-text query.

\paragraph{Visualization Conventions.}
\iffalse
We first describe the visualization conventions used
throughout the qualitative results in this section.
Motion sequences are visualized using shades of blue,
with lighter blue indicating earlier frames and darker
blue indicating later frames.
For clarity, global translation is removed, and poses
are arranged in chronological order.
This removal is applied only for visualization and does
not affect the motion representations used for retrieval.
An exception is the bottom example in
Fig.~\ref{fig:qual_klg}, where global translation
is preserved to better illustrate forward/backward movement.
\fi
The following conventions apply to the qualitative results in this section.
Motion sequences are shown in shades of blue, with lighter blue for earlier frames and darker blue for later frames.
For clarity, global translation is removed, and poses are arranged chronologically.
This removal is only for visualization and does not affect the motion representations used for retrieval.
The bottom example in Fig.~\ref{fig:qual_klg} retains global translation to illustrate forward/backward movement.

For retrieval, we display the top four samples in descending order of similarity.
Ground-truth samples are highlighted in green.
Since HumanML3D contains mirrored motions, the mirrored counterpart of the ground truth is highlighted in orange when present.
For emotion classification on PerMo-Emotion, green bars indicate the ground-truth emotion, while red bars indicate incorrectly predicted emotions.

\subsection{Zero-Shot Generalization}
\label{sec:zeroshot_retrieval_supp}

\paragraph{Quantitative Results.}
Table~\ref{tab:zeroshot_retrieval_full} presents the full zero-shot retrieval results on Motion-X and SnapMoGen under the All and Small-batch protocols.
Our method consistently outperforms existing methods across all metrics on both datasets, even when trained only on HumanML3D.
Incorporating additional motion datasets further improves retrieval performance in both directions.
These results demonstrate strong zero-shot generalization across motion datasets without requiring Motion--Text pairs during training.

\paragraph{Effect of CSLS on Supervised Baselines.}
For a fair comparison, we also apply CSLS to
MoPatches and SGAR on Motion-X and SnapMoGen.
As shown in Table~\ref{tab:baseline_csls},
CSLS does not improve M2T R@1 for either method.
Although CSLS reduces hubness skewness in three
of the four settings, these reductions do not
translate into retrieval improvements.
This suggests that reducing hubness alone does
not necessarily improve retrieval accuracy.

\paragraph{Qualitative Results.}
Figs.~\ref{fig:qual_motionx} and \ref{fig:qual_permo}
present qualitative zero-shot retrieval and emotion
classification results on Motion-X under the Small-batch
protocol and PerMo-Emotion, respectively.
For Motion-X, our method is trained on HumanML3D,
NTU RGB+D 120, and SnapMoGen, while for PerMo-Emotion,
it is trained on HumanML3D, Motion-X,
NTU RGB+D 120, and SnapMoGen.

On Motion-X, our method successfully retrieves
motions corresponding to complex, context-rich
descriptions, such as pouring water into a cup and
throwing a javelin, ranking the ground-truth motions
first in both cases.
Notably, these descriptions involve object interactions
and detailed action sequences, despite the motion
encoder receiving only skeletal information.

On PerMo-Emotion, our method captures emotional
nuances beyond the action categories themselves.
For example, although punching is commonly associated
with anger, our method correctly identifies a punching
motion expressing sadness.
Similarly, it correctly recognizes happy hopping and
fearful walking, whereas SGAR misclassifies both
as strained.
These examples suggest that our method can associate
skeletal motion patterns with high-level semantic
contexts and subtle emotional expressions, even
without Motion--Text supervision.

%フル結果
\begin{table*}[t]
\centering
\small
\setlength{\tabcolsep}{2.7pt}
\renewcommand{\arraystretch}{1.08}
\caption{Zero-shot retrieval results on Motion-X and SnapMoGen.
We report Recall@K (\%) and median rank (MedR) under the
All and Small-batch protocols.
H, M, N, and S denote HumanML3D, Motion-X,
NTU RGB+D 120, and SnapMoGen, respectively.}
\vspace*{-2mm}
\begin{tabular}{ll l ccccc c ccccc c}
\toprule
\multirow{2}{*}{Protocol} & \multirow{2}{*}{Train data} & \multirow{2}{*}{Methods}
& \multicolumn{6}{c}{Text-to-motion retrieval}
& \multicolumn{6}{c}{Motion-to-text retrieval} \\
\cmidrule(lr){4-9}\cmidrule(lr){10-15}
& & 
& R@1$\uparrow$ & R@2$\uparrow$ & R@3$\uparrow$ & R@5$\uparrow$ & R@10$\uparrow$ & MedR$\downarrow$
& R@1$\uparrow$ & R@2$\uparrow$ & R@3$\uparrow$ & R@5$\uparrow$ & R@10$\uparrow$ & MedR$\downarrow$ \\
\midrule

\multicolumn{15}{c}{Test data: \textbf{Motion-X}} \\
\midrule

\multirow{6}{*}{All}
& H
& Guo
& 1.08 & 1.78 & 2.71 & 3.56 & 5.96 & 223.0
& 0.62 & 1.08 & 1.78 & 2.94 & 4.80 & 250.0 \\
&H & TMR
& 1.47 & 2.63 & 3.40 & 5.49 & 9.13 & 205.0
& 1.47 & 3.09 & 4.95 & 6.11 & 9.51 & 223.0 \\
&H & MoPatches
& 2.09 & 3.17 & 4.02 & 5.96 & 10.21 & 165.0
& 1.47 & 2.94 & 5.03 & 7.27 & 11.14 & 147.0 \\
&H & SGAR
& 2.09 & 3.09 & 4.49 & 7.19 & 11.52 & 140.0
& 2.40 & 3.56 & 4.95 & 7.73 & 12.53 & 126.0 \\
&H & Ours
& 4.11 & 6.97 & 9.22 & 12.78 & 17.51 & 103.0
& 3.41 & 6.43 & 8.52 & 11.70 & 17.27 & 101.0 \\
&H+N+S & Ours
& \redbf{5.03} & \redbf{8.13} & \redbf{10.84} & \redbf{14.25} & \redbf{20.76} & \redbf{72.0}
& \redbf{4.65} & \redbf{7.51} & \redbf{9.30} & \redbf{12.86} & \redbf{18.36} & \redbf{82.0} \\
\midrule

\multirow{6}{*}{Small-batch}
& H
& Guo
& 15.08 & 24.22 & 32.03 & 46.25 & 66.33 & 6.53
& 13.28 & 21.80 & 29.92 & 42.11 & 65.94 & 6.90 \\
&H & TMR
& 17.58 & 27.27 & 35.55 & 48.59 & 65.39 & 6.45
& 17.89 & 28.05 & 34.92 & 46.64 & 65.47 & 6.59 \\
&H & MoPatches
& 22.50 & 33.59 & 40.39 & 51.56 & 71.80 & 5.36
& 23.28 & 35.70 & 44.38 & 56.64 & 73.91 & 4.48 \\
&H & SGAR
& 22.34 & 34.92 & 43.59 & 56.41 & 73.52 & 4.63
& 25.16 & 37.66 & 47.81 & 58.05 & 74.53 & 4.22 \\
& H& Ours
& 30.70 & 43.28 & 51.56 & 61.72 & 77.42 & 3.69
& 27.81 & 40.94 & 51.41 & 62.66 & 79.45 & 3.66 \\
& H+N+S& Ours
& \redbf{34.22} & \redbf{48.44} & \redbf{57.19} & \redbf{66.48} & \redbf{80.08} & \redbf{2.98}
& \redbf{32.89} & \redbf{46.33} & \redbf{55.16} & \redbf{66.88} & \redbf{83.05} & \redbf{3.19} \\

\midrule

\multicolumn{15}{c}{Test data: \textbf{SnapMoGen}} \\
\midrule

\multirow{6}{*}{All}
& H & Guo
& 0.36 & 0.75 & 0.97 & 1.26 & 2.51 & 748.0
& 0.48 & 0.58 & 0.92 & 1.28 & 2.08 & 773.0 \\

& H & TMR
& 1.09 & 2.03 & 2.78 & 3.89 & 7.06 & 311.0
& 1.33 & 2.01 & 2.64 & 3.75 & 5.92 & 378.0 \\

& H & MoPatches
& 1.86 & 3.46 & 4.88 & 7.45 & 11.90 & 139.0
& 2.85 & 4.67 & 6.67 & 9.53 & 14.94 & 119.0 \\

& H & SGAR
& 1.79 & 3.70 & 4.98 & 7.81 & 13.27 & 140.0
& 2.49 & 3.94 & 5.49 & 7.93 & 12.84 & 147.0 \\

& H & Ours
& 2.51 & 4.91 & 6.62 & 9.82 & 15.35 & 97.5
& 3.48 & 5.29 & 7.54 & 11.10 & 17.00 & 83.0 \\

& H+M+N & Ours
& \redbf{3.00} & \redbf{5.92} & \redbf{8.08}
& \redbf{11.77} & \redbf{18.88} & \redbf{71.0}
& \redbf{4.45} & \redbf{6.77} & \redbf{9.19}
& \redbf{13.37} & \redbf{21.49} & \redbf{65.0} \\

\midrule

\multirow{6}{*}{Small-batch}
& H & Guo
& 15.73 & 25.08 & 32.72 & 45.20 & 65.75 & 6.60
& 14.76 & 24.79 & 32.09 & 42.99 & 63.60 & 6.97 \\

& H & TMR
& 28.77 & 43.31 & 52.28 & 64.16 & 81.90 & 3.43
& 25.33 & 38.92 & 49.03 & 61.15 & 79.09 & 3.90 \\

& H & MoPatches
& 42.07 & 58.96 & 68.22 & 78.74 & 91.22 & 1.97
& 44.01 & 60.30 & 70.55 & 80.63 & 92.25 & 1.85 \\

& H & SGAR
& 41.06 & 57.80 & 67.69 & 78.94 & 91.13 & 2.06
& 40.01 & 56.93 & 66.36 & 77.58 & 90.72 & 2.12 \\

& H & Ours
& 48.38 & 64.85 & 74.96 & 85.92 & 95.88 & 1.61
& 49.74 & 67.67 & 77.54 & 87.11 & 95.54 & 1.52 \\

& H+M+N & Ours
& \redbf{52.89} & \redbf{70.38} & \redbf{79.88}
& \redbf{89.02} & \redbf{96.92} & \redbf{1.39}
& \redbf{54.22} & \redbf{71.38} & \redbf{80.01}
& \redbf{89.02} & \redbf{97.14} & \redbf{1.34} \\

\bottomrule
\end{tabular}
\label{tab:zeroshot_retrieval_full}
\end{table*}

\begin{table}[t]
\centering
\small
\caption{Effect of CSLS on supervised baselines for motion-to-text retrieval under the Small-batch protocol.}
\label{tab:baseline_csls}
\vspace*{-2mm}
\begin{tabular}{llcc}
\toprule
Test data & Method & R@1$\uparrow$ & Skewness$\downarrow$ \\
\midrule
\multirow{4}{*}{Motion-X}
 & MoPatches        & \redbf{23.28} & 2.99 \\
 & MoPatches + CSLS & 22.58 & \redbf{2.92} \\
 & SGAR             & \redbf{25.16} & 3.58 \\
 & SGAR + CSLS      & 24.45 & \redbf{3.34} \\
\midrule
\multirow{4}{*}{SnapMoGen}
 & MoPatches        & \redbf{44.01} & 3.02 \\
 & MoPatches + CSLS & 43.50 & \redbf{2.73} \\
 & SGAR             & \redbf{40.01} & \redbf{3.24} \\
 & SGAR + CSLS      & 39.55 & 3.28 \\
\bottomrule
\end{tabular}
\end{table}

\begin{figure*}
  \begin{center}
    \includegraphics[width=160mm]{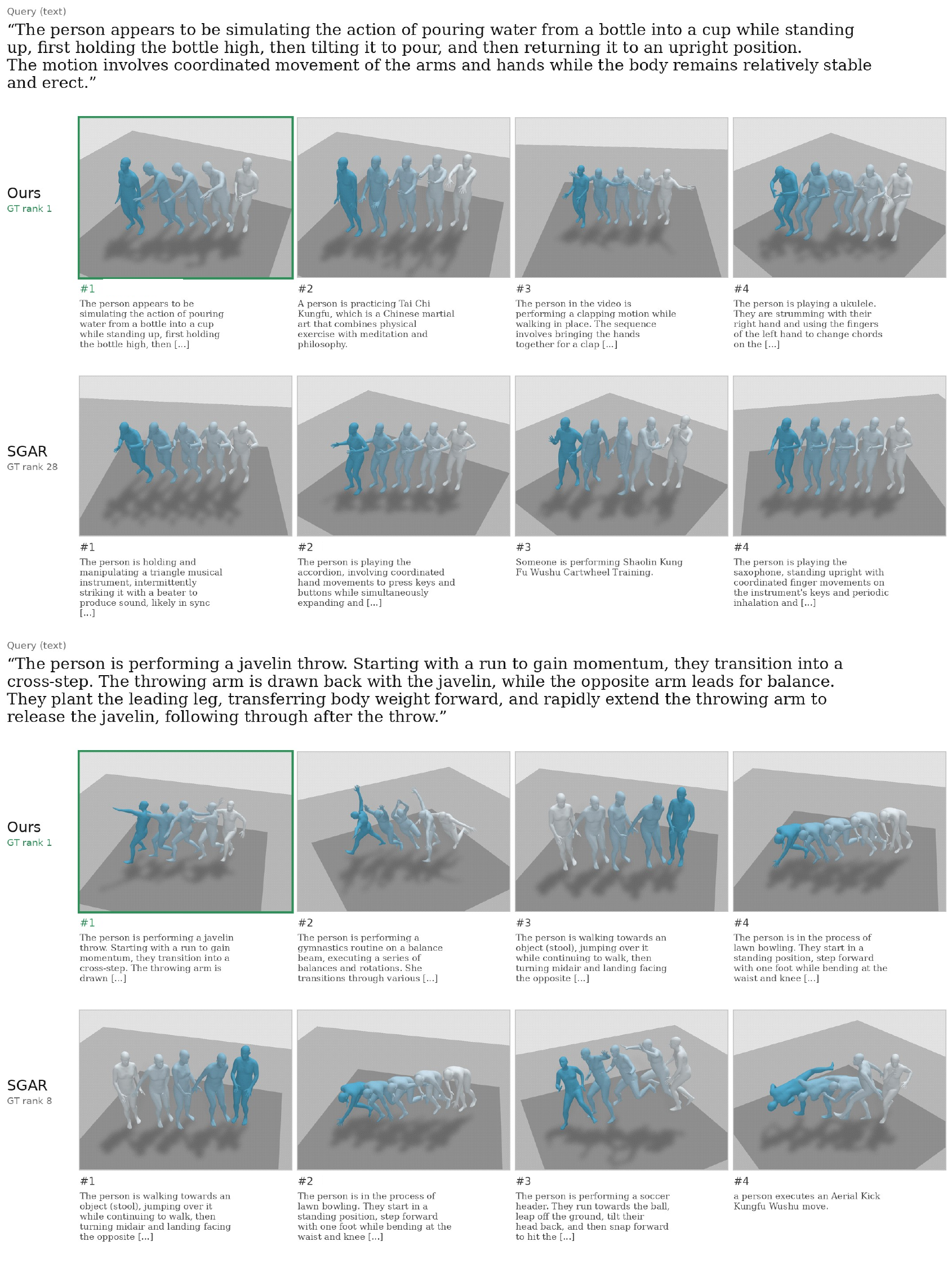}
  \end{center}
  \vspace{-2mm}
  \caption{Qualitative zero-shot T2M retrieval results
on Motion-X, illustrating the ability of our method
to associate skeletal motions with complex,
context-rich action descriptions.}
  \label{fig:qual_motionx}
\end{figure*}

\begin{figure*}[t]
  \begin{center}
    \includegraphics[width=\textwidth]{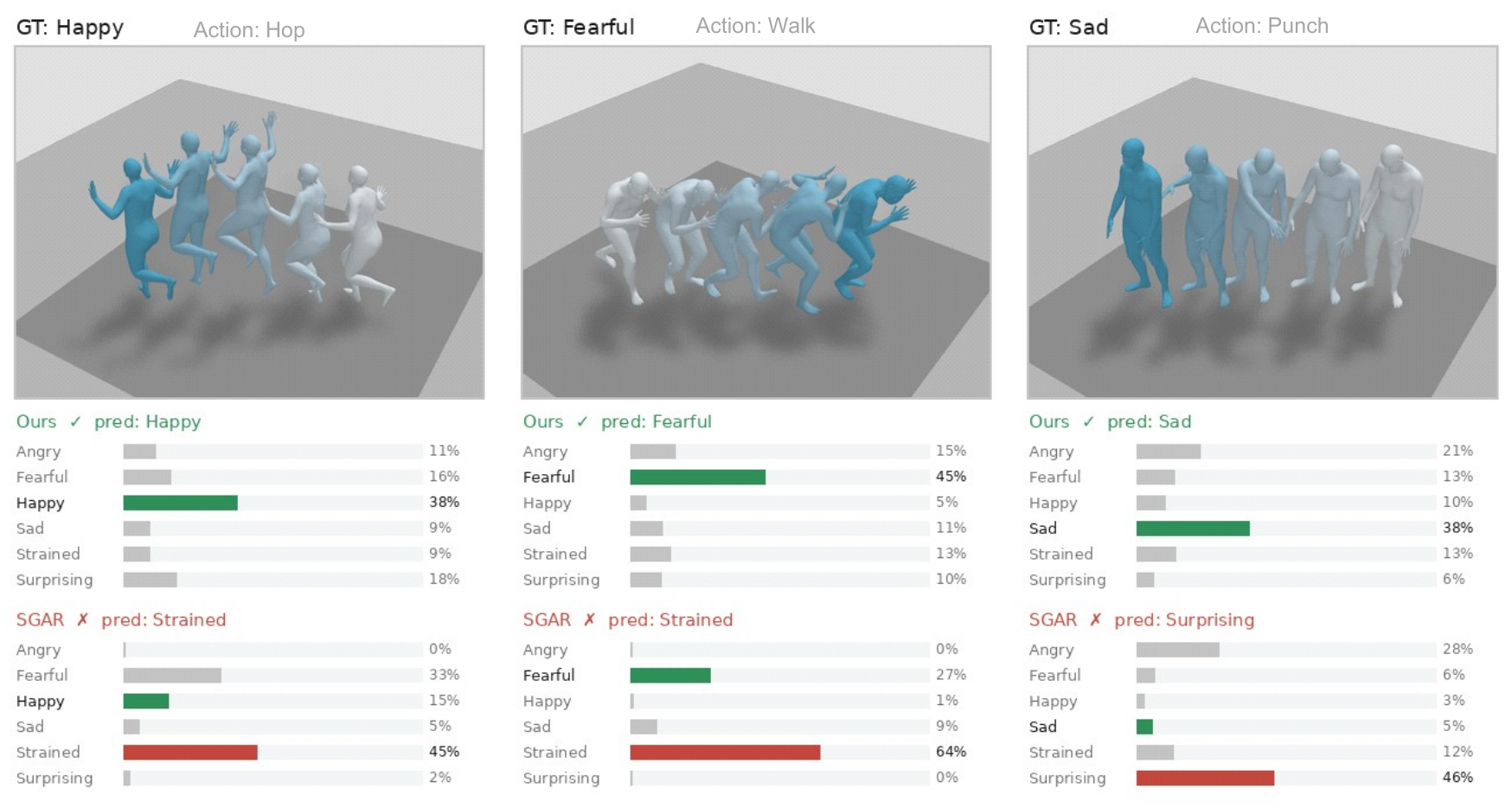}
  \end{center}
  \caption{Qualitative zero-shot emotion classification
results on PerMo-Emotion, demonstrating the ability
of our method to distinguish emotional expressions
beyond action categories.}
  \label{fig:qual_permo}
  \vspace*{10mm}
\end{figure*}

\subsection{In-Domain Retrieval}
\label{sec:indomain_retrieval_supp}

\paragraph{Quantitative Results.}
Table~\ref{tab:indomain_retrieval_full} presents the full
in-domain retrieval results on HumanML3D under the All
and Small-batch protocols.
Although our method does not use Motion--Text pairs
during training, it achieves competitive performance
with several existing methods under both
protocols.
Furthermore, fine-tuning with only 5\% of the
Motion--Text pairs substantially improves retrieval
performance in both directions, narrowing the gap
with fully supervised methods.
These results demonstrate that the learned motion
representations can be effectively adapted to
in-domain retrieval with limited Motion--Text supervision.

\paragraph{Qualitative Results.}
Figs.~\ref{fig: qual_humanml3d_t2m} and
\ref{fig: qual_humanml3d_m2t} present qualitative
retrieval results on HumanML3D under the All protocol.
The model is trained on HumanML3D, Motion-X,
NTU RGB+D 120, and SnapMoGen,
without Motion--Text fine-tuning.

In M2T retrieval, our method accurately captures
complex whole-body movements, such as performing
a handstand, swimming, and transitioning from
lying down to standing.
In T2M retrieval, it successfully retrieves
fine-grained upper-body movements, such as
lifting a drink with the left hand.
Furthermore, it captures sequential actions,
such as running forward, bending down, and
picking up an object.
These results demonstrate that our method
captures both fine-grained body movements
and complex temporal action sequences.

\begin{table*}[t]
\centering
\caption{In-domain text-to-motion (T2M) and motion-to-text
(M2T) retrieval results on HumanML3D. We report
R@K (\%) and median rank (MedR) under the All
and Small-batch protocols.}
\label{tab:indomain_retrieval_full}
\vspace*{2mm}
\scriptsize
\setlength{\tabcolsep}{2.7pt}
\renewcommand{\arraystretch}{1.08}
\resizebox{\textwidth}{!}{%
\begin{tabular}{@{}lll*{12}{r}@{}}
\toprule
\multirow{2}{*}{Protocol}
& \multirow{2}{*}{Train data}
& \multirow{2}{*}{Methods}
& \multicolumn{6}{c}{Text-to-motion retrieval}
& \multicolumn{6}{c}{Motion-to-text retrieval} \\
\cmidrule(lr){4-9}\cmidrule(l){10-15}
& &
& R@1$\uparrow$ & R@2$\uparrow$ & R@3$\uparrow$
& R@5$\uparrow$ & R@10$\uparrow$ & MedR$\downarrow$
& R@1$\uparrow$ & R@2$\uparrow$ & R@3$\uparrow$
& R@5$\uparrow$ & R@10$\uparrow$ & MedR$\downarrow$ \\
\midrule
\multirow{9}{*}{All}
& H
& TEMOS
& 2.12 & 4.09 & 5.87 & 8.26 & 13.52 & 173.0
& 3.86 & 4.54 & 6.94 & 9.38 & 14.00 & 183.3 \\
&H & Guo
& 1.80 & 3.42 & 4.79 & 7.12 & 12.47 & 81.0
& 2.92 & 3.74 & 6.00 & 8.36 & 12.95 & 81.5 \\
&H & MotionCLIP
& 2.33 & 5.85 & 8.93 & 12.77 & 18.14 & 103.0
& 5.12 & 6.97 & 8.35 & 12.46 & 19.02 & 91.4 \\
&H & TMR
& 5.68 & 10.59 & 14.04 & 20.34 & 30.94 & 28.0
& 9.95 & 12.44 & 17.95 & 23.56 & 32.69 & 28.5 \\
&H & MoPatches
& \underline{7.30} & \underline{13.78} & \underline{18.54}
& \underline{25.71} & \underline{38.14} & \underline{18.0}
& \underline{11.56} & \underline{14.94} & \underline{21.15}
& \underline{28.22} & \underline{38.78} & \underline{19.0} \\
&H & LAVIMO
& 6.37 & 11.84 & 15.60 & 21.95 & 33.67 & 24.0
& 9.72 & 13.33 & 18.73 & 25.00 & 36.55 & 22.5 \\
&H & SGAR
& \redbf{8.71} & \redbf{15.31} & \redbf{19.64}
& \redbf{27.76} & \redbf{40.85} & \redbf{17.0}
& \redbf{12.61} & \redbf{16.77} & \redbf{23.65}
& \redbf{30.54} & \redbf{41.38} & \redbf{16.0} \\
&H+M+N+S & Ours
& 3.49 & 6.34 & 8.67 & 11.86 & 17.54 & 87.0
& 5.43 & 7.73 & 10.99 & 14.17 & 20.16 & 82.0 \\
&H+M+N+S & Ours + 5\% M--T FT
& 6.00 & 10.52 & 14.30 & 20.03 & 29.56 & 30.0
& 8.69 & 12.07 & 17.06 & 22.63 & 31.09 & 29.5 \\
\midrule
\multirow{9}{*}{Small-batch}
&H
& TEMOS
& 40.49 & 53.52 & 61.14 & 70.96 & 84.15 & 2.33
& 39.96 & 53.49 & 61.79 & 72.40 & 85.89 & 2.33 \\
&H & Guo
& 52.48 & 71.05 & 80.65 & 89.86 & 96.58 & 1.39
& 52.00 & 71.21 & 81.11 & 89.87 & 96.78 & 1.38 \\
&H & MotionCLIP
& 46.24 & 60.25 & 68.93 & 80.47 & 91.35 & 1.88
& 44.76 & 56.81 & 65.22 & 77.83 & 90.19 & 2.03 \\
&H & TMR
& 67.16 & 81.32 & 86.81 & 91.43 & 95.36 & 1.04
& 67.97 & 81.20 & 86.35 & 91.70 & 95.27 & 1.03 \\
&H & MoPatches
& \underline{73.08} & \underline{85.83} & \underline{89.96}
& 93.61 & 96.81 & \redbf{1.00}
& \underline{72.83} & \underline{86.29} & \underline{90.28}
& 93.86 & 96.92 & \redbf{1.00} \\
&H & LAVIMO
& 68.58 & 81.04 & 85.02 & 88.77 & 92.58 & \underline{1.01}
& 68.64 & 81.06 & 85.52 & 88.76 & 92.82 & \underline{1.01} \\
&H & SGAR
& \redbf{75.39} & \redbf{88.07} & \redbf{92.45}
& \redbf{95.69} & \underline{97.81} & \redbf{1.00}
& \redbf{76.00} & \redbf{88.62} & \redbf{92.50}
& \redbf{95.55} & \underline{98.08} & \redbf{1.00} \\
&H+M+N+S & Ours
& 51.28 & 67.61 & 76.46 & 86.02 & 94.71 & 1.45
& 51.73 & 68.70 & 77.74 & 87.41 & 95.96 & 1.42 \\
&H+M+N+S & Ours + 5\% M--T FT
& 67.18 & 82.30 & 88.82 & \underline{94.02} & \redbf{98.24} & \underline{1.01}
& 67.88 & 81.93 & 88.53 & \underline{94.48} & \redbf{98.56} & \underline{1.01} \\
\bottomrule
\end{tabular}%
}
\end{table*}

\begin{figure*}[t]
  \begin{center}
    \includegraphics[width=\textwidth]{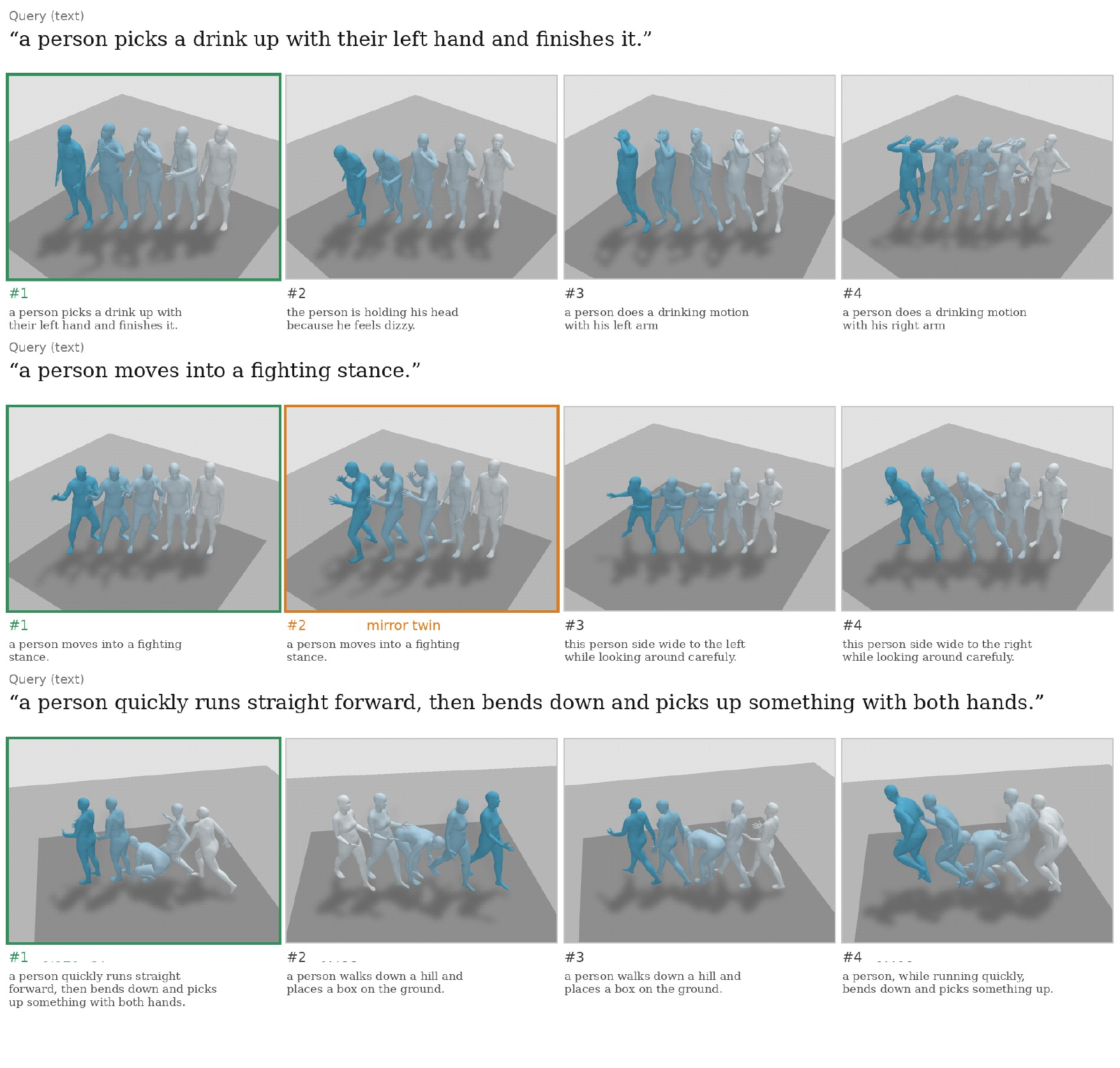}
  \end{center}
  \vspace{-12mm}
  \caption{Qualitative T2M in-domain retrieval results on
HumanML3D, demonstrating fine-grained body-part
understanding and sequential action retrieval.}
  \label{fig: qual_humanml3d_t2m}
\end{figure*}

\begin{figure*}[t]
  \begin{center}
    \includegraphics[width=\textwidth]{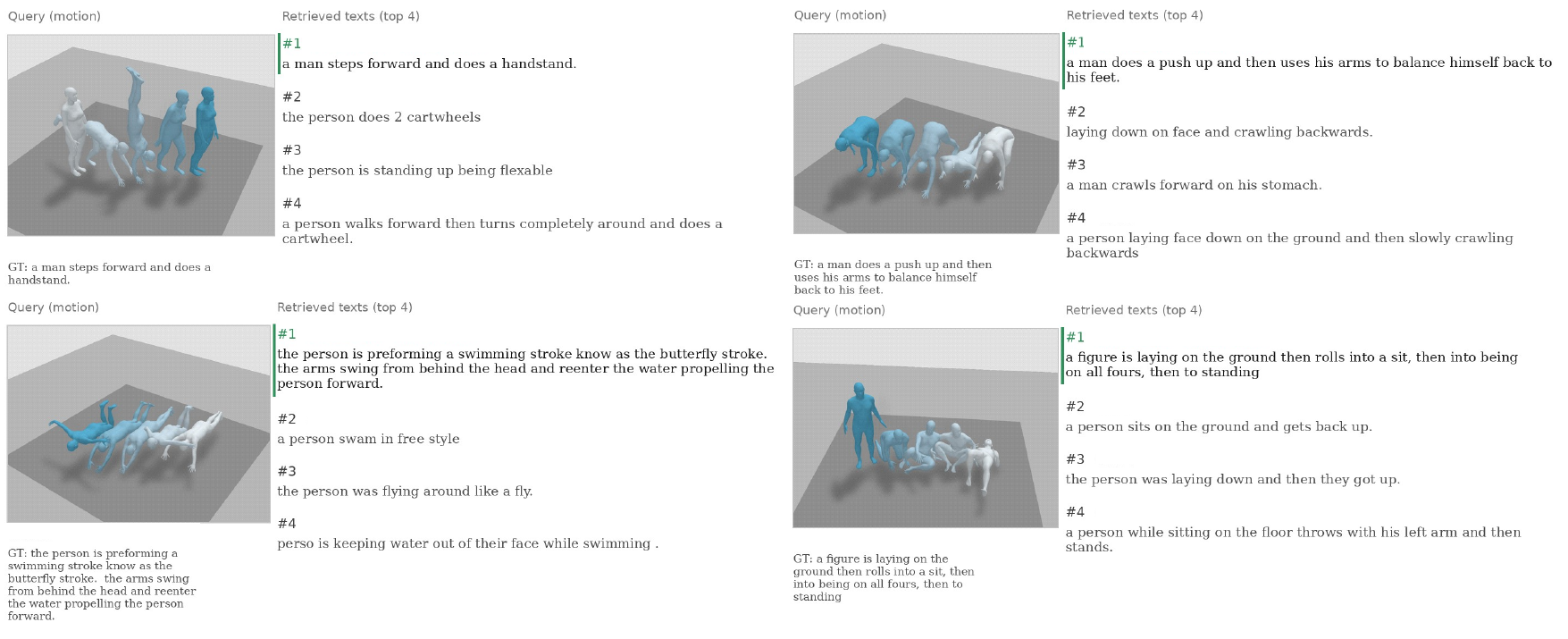}
  \end{center}
  \vspace{-6mm}
  \caption{Qualitative M2T in-domain retrieval results on HumanML3D, showing the ability to capture complex whole-body motion.}
  \label{fig: qual_humanml3d_m2t}
  \vspace*{-2mm}
\end{figure*}

\subsection{Comparison with Pseudo-Caption-Based Learning}
\label{subsec:simple_baseline_supp}

\paragraph{Pseudo-Caption Generation.}
We generate pseudo-captions by prompting Qwen3-VL-32B to describe rendered HumanML3D motion videos in the style of the original annotations.
Since previous work~\cite{TMR++} reports that captioning styles can affect retrieval performance, we adopt few-shot prompting.
Specifically, we provide each rendered video along with the following prompt, where \texttt{\{examples\}} contains 10 captions randomly sampled from the HumanML3D training split:

\begin{tcolorbox}[
    colback=gray!5,
    colframe=gray!50,
    title={Prompt for Pseudo-Caption Generation},
    fonttitle=\bfseries,
    boxrule=0.5pt,
    arc=1mm,
    left=6pt,
    right=6pt,
    top=5pt,
    bottom=5pt
]
\small
Describe the movement of the person in this video in
one sentence, in the same style as the following
example annotations of human motion:

\texttt{\{examples\}}

Describe only the body movement (not the person's
appearance, clothing, or the background).
Use left and right from the person's own perspective.
Answer with the description only.
\end{tcolorbox}
%Pseudo-Captionの作り方
%Pseudo-CaptionはHumanML3D のレンダリング動画をQwen3-VL32Bに見せて，HumanML3D 風のキャプションを付ける．既存研究において，キャプションのスタイルの違いが検索性能に影響を及ぼすことが報告されているため，Few-shotでキャプショニングをする．
%具体的には，レンダリング動画と以下のようなプロンプトをQwen3-VL32Bに入力して，キャプショニングをする．プロンプトの{examples}にはtrain splitからランダムにサンプリングされた10個のキャプションを入れる．
%"""Describe the movement of the person in this video in one sentence, in the same style as the following example annotations of human motion:
%{examples}
%Describe only the body movement (not the person's appearance, clothing, or the background). Use left and right from the person's own perspective. Answer with the description only."""

\paragraph{Training configurations.}
We train the model using an InfoNCE loss on Motion--Text pairs.
As in our motion--video alignment training, we freeze the text encoder and train only the motion encoder.
All other training configurations, including the optimizer and learning rate, are kept identical to those of our proposed method.
Neither the Frozen-Teacher Bank nor KLG is used during
training, and CSLS is not applied at inference.
%学習設定
%学習はMotion-Text pairsを用いたInfoNCE損失を用いて実施されます．提案手法との公平な比較のためテキストエンコーダは凍結し，モーションエンコーダのみを学習します．そのほかのoptimizerや学習率の設定は提案手法の設定と同じです．

\subsection{Cross-Teacher Generalization and Component Ablations}
\label{sec:ablation_study_supp}

To further evaluate the generalizability of our framework
across different VLEMs, we conduct additional component
ablations using Qwen3-VL-Embedding.
While the main paper primarily examines the contributions
of individual components using WeMM-Embedding-9B
(Sec.~\textcolor{cvprblue}{5.5} of the main paper), this experiment investigates
whether their effectiveness is preserved when the teacher
model is replaced.
We use the same training datasets and evaluation protocol
to ensure a consistent comparison.

Table~\ref{tab:ablation_qwen} presents the ablation results
on HumanML3D.
Consistent with the results using WeMM-Embedding-9B,
the Frozen-Teacher Bank and CSLS primarily improve
motion-to-text retrieval, increasing R@1 from
38.28\% to 42.63\%.
Furthermore, adding KLG improves R@1 in both
retrieval directions, reaching 43.75\% for T2M
and 44.50\% for M2T.
These results demonstrate that the complementary
contributions of the proposed components are
preserved across different teacher models.

\begin{table}[t]
\centering
\caption{Component ablation study using Qwen3-VL-Embedding
on HumanML3D under the Small-batch protocol.
Components are incrementally added to assess their effects on retrieval performance. All models are trained on H+M+N+S.}
\label{tab:ablation_qwen}
\scriptsize
\setlength{\tabcolsep}{2.5pt}
\renewcommand{\arraystretch}{1.08}
\resizebox{\columnwidth}{!}{%
\begin{tabular}{@{}ll*{6}{r}@{}}
\toprule
\multirow{2}{*}{Test data}
& \multirow{2}{*}{Methods}
& \multicolumn{3}{c}{T2M}
& \multicolumn{3}{c}{M2T} \\
\cmidrule(lr){3-5}\cmidrule(l){6-8}
& & R@1$\uparrow$ & R@5$\uparrow$ & MedR$\downarrow$
& R@1$\uparrow$ & R@5$\uparrow$ & MedR$\downarrow$ \\
\midrule

\multirow{4}{*}{HumanML3D}
& Ours (Base)
& 41.69 & 77.87 & 2.11
& 38.28 & 76.69 & 2.24 \\

& + Teacher Bank
& 41.69 & 77.81 & 2.10
& 40.28 & 77.94 & 2.08 \\

& + CSLS
& 41.69 & 77.81 & 2.10
& 42.63 & 80.34 & 1.98 \\

& + KLG (Ours)
& \redbf{43.75} & \redbf{79.97} & \redbf{1.95}
& \redbf{44.50} & \redbf{82.32} & \redbf{1.85} \\
\bottomrule
\end{tabular}%
}
\end{table}

\subsection{Comparison with Motion--Text Supervision}
\label{sec:backbone_analysis_supp}

\paragraph{Training configurations.}
We consider three settings for the text encoder: freezing all parameters, adapting with LoRA, and fine-tuning only the last two layers.
In all three settings, the models are trained using an InfoNCE loss on Motion--Text pairs.
All other training configurations, including the optimizer and learning rate, are kept identical to those of our proposed method. Neither the Frozen-Teacher Bank nor KLG is used during
training, and CSLS is not applied at inference.
%学習設定
%重みを凍結する場合、LoRAによる適応を行う場合、最終2層のみをファインチューニングする場合の3種類の設定のいずれも学習はMotion-Text pairsを用いたInfoNCE損失を用いて実施されます．また，そのほかのoptimizerや学習率の設定は提案手法の設定と同じです．

\subsection{Fine-Tuning with Varying Training Data Sizes}
\label{sec:few_shot_ft_supp}

\paragraph{Training configurations.}
We use the Adam optimizer with a learning rate of
$5\times10^{-5}$, a batch size of 256, and 200 training
steps. When the number of training samples is smaller
than 256, the batch size is adjusted accordingly.
We use only the InfoNCE loss and train the motion
encoder and MLP projection heads attached to both
encoders, while keeping the text encoder frozen.

\paragraph{Quantitative Results.}
We further evaluate label-efficient adaptation under the
All protocol on HumanML3D (Table~\ref{tab:data_ratio_all}).
With only 25\% of the training pairs, \ourmethod surpasses
fully supervised MoPatches in T2M R@1 (7.71\% vs. 7.30\%).
Although it remains below SGAR, these results demonstrate
the potential of label-efficient adaptation under the more
challenging full-gallery retrieval setting.

To assess the effect of Motion--Video pretraining on
label-efficient adaptation, we also train a model without
it, using the same pretrained Pose Encoder and Temporal
Encoder initialization described in Sec.~\ref{subsec:imple_supp}.
To isolate the effect of Motion--Video pretraining,
we keep the adaptation and inference protocols identical,
including the 200-step training budget and CSLS for
M2T retrieval.
Under this fixed budget, Motion--Video pretraining
consistently improves retrieval performance across all
evaluated training data proportions.
For example, with 25\% of the pairs, it improves T2M and M2T
R@1 from 2.69\% to 7.71\% and from 3.99\% to 10.95\%,
respectively.
This comparison focuses on label-efficient adaptation under
a limited fine-tuning budget rather than the performance
of models trained to convergence.

\begin{table}[t]
\centering
\caption{Label-efficient adaptation under the All protocol
on HumanML3D with varying proportions of motion--text
pairs. 
Both settings use the same pretrained Pose Encoder.
Only the ``With Motion--Video pretraining (Ours)'' setting pretrains the Temporal Encoder and projection head on Motion--Video pairs.}
\label{tab:data_ratio_all}
\vspace*{0mm}
\scriptsize
\setlength{\tabcolsep}{2.5pt}
\renewcommand{\arraystretch}{1.08}
\resizebox{\columnwidth}{!}{%
\begin{tabular}{@{}l*{6}{r}@{}}
\toprule
\multirow{2}{*}{Train data}
& \multicolumn{3}{c}{T2M}
& \multicolumn{3}{c}{M2T} \\
\cmidrule(lr){2-4}\cmidrule(l){5-7}
& R@1$\uparrow$ & R@5$\uparrow$ & MedR$\downarrow$
& R@1$\uparrow$ & R@5$\uparrow$ & MedR$\downarrow$ \\
\midrule
\multicolumn{7}{l}{\textbf{Without Motion--Video pretraining}} \\
0.1\% & 0.09 & 0.84 & 1013.0 & 0.18 & 0.52 & 1020.8 \\
1\%   & 1.16 & 4.20 & 230.5  & 1.55 & 4.68 & 242.3 \\
5\%   & 2.60 & 9.79 & 72.5   & 3.58 & 10.36 & 74.5 \\
10\%  & 2.58 & 10.45 & 61.5  & 3.67 & 11.27 & 63.0 \\
25\%  & 2.69 & 11.29 & 53.0  & 3.99 & 12.25 & 52.5 \\
50\%  & 2.69 & 10.68 & 53.0  & 3.47 & 11.61 & 53.0 \\
\midrule
\multicolumn{7}{l}{\textbf{With Motion--Video pretraining (Ours)}} \\
0\%   & 3.49 & 11.86 & 87.0 & 5.43 & 14.17 & 82.0 \\
0.1\% & 2.92 & 10.33 & 96.0 & 3.81 & 10.13 & 102.8 \\
1\%   & 4.65 & 15.03 & 51.0 & 5.82 & 16.04 & 49.0 \\
5\%   & 6.00 & 20.03 & 30.0 & 8.69 & 22.63 & 29.5 \\
10\%  & 6.30 & 20.60 & 26.0 & 8.96 & 23.45 & 24.0 \\
25\%  & \underline{7.71} & 24.45 & 21.0 & 10.95 & 26.60 & 19.5 \\
50\%  & 7.69 & \underline{26.07} & 20.0 & 10.88 & 27.44 & \underline{18.5} \\
\midrule
\multicolumn{7}{l}{\textbf{Fully supervised baselines}} \\
MoPatches & 7.30 & 25.71 & \underline{18.0} & \underline{11.56} & \underline{28.22} & 19.0 \\
SGAR & \redbf{8.71} & \redbf{27.76} & \redbf{17.0}
     & \redbf{12.61} & \redbf{30.54} & \redbf{16.0} \\
\bottomrule
\end{tabular}%
}
\end{table}

\subsection{Compatibility with Motion Generation Representations}
\label{subsec:comp_263d_supp}

Many existing motion generation models employ the 263-dimensional motion representation used in HumanML3D, whereas our method operates on COCO-format skeletal representations. To use our method as an evaluator or as guidance during motion generation, compatibility with the 263D representation is required.

To examine this compatibility, we convert the 263D representation into COCO-format joint coordinates. Specifically, we first recover the 3D positions of 22 joints from the 263D representation using the standard recovery procedure provided by HumanML3D.
We project the recovered 3D joints into 2D and directly use the corresponding coordinates for ten COCO keypoints (shoulders, elbows, wrists, knees, and ankles).
We estimate the remaining seven COCO keypoints (left and right hips, nose, eyes, and ears) using linear regression.
The regressor is trained on paired projected joints and 2D COCO17 keypoints extracted by ViTPose from rendered HumanML3D training videos.

Table~\ref{tab:motion_conversion} presents the retrieval results on the HumanML3D test set. Despite the representation conversion, the resulting COCO17 keypoints preserve over 96\% of the original R@1 performance in both T2M and M2T retrieval. These results demonstrate that our method can also serve as an evaluator for existing motion generation models that output 263-dimensional motion features.
%多くの既存のモーション生成モデルではHumanML3Dで用いられる263Dのモーション表現が用いられる．一方，提案手法はCOCO形式のモーション表現を用いている．
%提案手法を評価器や生成時のガイダンスとして用いる場合には263Dの表現との互換性が必要となる．この互換性を検証するために，まずは263Dの表現をCOCO形式の骨格表現に変換する．具体的には，まず，HumanML3Dが提供する標準方法で263Dの表現から22関節の3D位置を復元する．次に，肩・肘・手首・膝・足首の10点は，対応する SMPL 関節をそのまま用いる．一方，左右の hip と顔の5点（鼻・目・耳）は22関節に含まれないため，線形回帰で推定する．回帰の学習には，HumanML3Dの訓練データのAMASS 由来モーションとレンダリング動画にViTPoseを適用することによって得られたCOCO17 の組を用いた．

%表?に結果を示す．この変換で得た COCO17 を HumanML3D test に入力しても，検索性能はT2M, M2TR@1の両方向で元の COCO17 の 約98% を保った．したがって本手法は，263次元特徴を出力する生成モデルの評価器としても利用できる．

\begin{table}[t]
\centering
\caption{Compatibility with motion generation representations
on HumanML3D under the Small-batch protocol.}
\label{tab:motion_conversion}
\scriptsize
\setlength{\tabcolsep}{2.5pt}
\renewcommand{\arraystretch}{1.08}
\resizebox{\columnwidth}{!}{%
\begin{tabular}{@{}ll*{6}{r}@{}}
\toprule
\multirow{2}{*}{Train data}
& \multirow{2}{*}{Representation}
& \multicolumn{3}{c}{T2M}
& \multicolumn{3}{c}{M2T} \\
\cmidrule(lr){3-5}\cmidrule(l){6-8}
& & R@1$\uparrow$ & R@5$\uparrow$ & MedR$\downarrow$
& R@1$\uparrow$ & R@5$\uparrow$ & MedR$\downarrow$ \\
\midrule
H+M+N+S & Original COCO
& 51.28 & 86.02 & 1.45
& 51.73 & 87.41 & 1.42 \\
H+M+N+S & 263D $\rightarrow$ COCO
& 49.34 & 85.56 & 1.57
& 50.50 & 86.18 & 1.51 \\
\bottomrule
\end{tabular}%
}
\end{table}

\subsection{Effect of KLG}
\label{sec:effect_klg_supp}

\paragraph{Sentence-Level Directional Grounding.}
In Sec.~\textcolor{cvprblue}{5.7} of the main paper, we evaluate zero-shot directional classification using words such as ``left'' and ``right.'' However, practical motion--text retrieval involves complete sentences rather than individual words. We therefore evaluate whether KLG improves directional grounding at the sentence level.

%HumanML3D contains original motions and their mirrored counterparts, with the corresponding captions differing in left/right expressions.
We select HumanML3D motion--caption pairs whose mirrored captions differ in left/right expressions.
Using these pairs, we construct a two-way zero-shot retrieval task. For text-to-motion (T2M), the model selects the matching motion from an original motion and its mirrored counterpart given a caption. Conversely, for motion-to-text (M2T), the model selects the matching caption from the original and left/right-swapped captions given a motion. The chance-level accuracy is 50\%.

Table~\ref{tab:klg_direction_sentence} presents the results. Both the teacher and the student without KLG perform near chance level in both directions, indicating that video-mediated alignment alone does not reliably distinguish left/right attributes even in complete sentences. In contrast, introducing KLG substantially improves accuracy to 71.7\% for T2M and 71.3\% for M2T when trained only on HumanML3D. Incorporating additional motion datasets further improves M2T accuracy to 75.0\%, while maintaining comparable T2M performance. These results demonstrate that KLG improves fine-grained directional grounding not only with isolated word prompts but also in sentence-level motion--language matching.

%main paperのSec.?の実験ではleft/right, forward/backwardという単語によってゼロショット分類を実施しましたが，実際の検索では文章が用いられるため，単語の代わりに文章を使った評価についても検討の余地があります．
%HumanML3Dには元のモーションとそのミラー版が含まれており，キャプションに含まれる左右も反転しています．そこで，これを用いて，左右だけが異なる文の対による2択のゼロショット評価を行いました．
%モーションに対して元の文とミラー版の文のどちらに近いか (M2T)，文に対して元のモーションとミラー版のどちらに近いか (T2M) を判定し，その正解率を評価します．
%チャンスレートは0.5となります．
%結果をTable?に示す．Teacherと w/o KLGがいずれもチャンスレート付近だった．

\begin{table}[t]
\centering
\caption{Sentence-level zero-shot left/right accuracy (\%).
%Each query is a pair: a motion and its mirrored version, or a caption and its mirrored caption with left and right swapped.
Each query is matched against two candidates: a motion and its mirrored counterpart (T2M), or a caption and its left/right-swapped counterpart (M2T).
}
\label{tab:klg_direction_sentence}
\small
\setlength{\tabcolsep}{6pt}
\renewcommand{\arraystretch}{1.08}
\begin{tabular}{@{}llcc@{}}
\toprule
Methods & Train data & T2M & M2T \\
\midrule
Teacher (WeMM) & -       & 49.0 & 49.1 \\
w/o KLG        & H       & 47.8 & 48.4 \\
w/ KLG         & H       & \redbf{71.7} & 71.3 \\
w/ KLG         & H+M+N+S &71.4 & \redbf{75.0} \\
\bottomrule
\end{tabular}
\end{table}

\paragraph{Qualitative Results.}
Fig.~\ref{fig:qual_klg} presents qualitative T2M
retrieval results on HumanML3D under the All protocol,
comparing models with and without KLG.
Both models are trained on HumanML3D, Motion-X,
NTU RGB+D 120, and SnapMoGen.
For the query "kick right leg step back," the model
without KLG retrieves a mirrored motion involving
the left leg at rank 1, whereas KLG enables the
correct motion to be retrieved at rank 1.
Similarly, for the query "a person takes 3 steps
backwards," KLG improves the ground-truth rank
from 30 to 3.
These examples illustrate that KLG improves the
grounding of fine-grained directional attributes,
such as left versus right and forward versus
backward, in the language embedding space.

\begin{figure*}[t]
  \begin{center}
    \includegraphics[width=\textwidth]{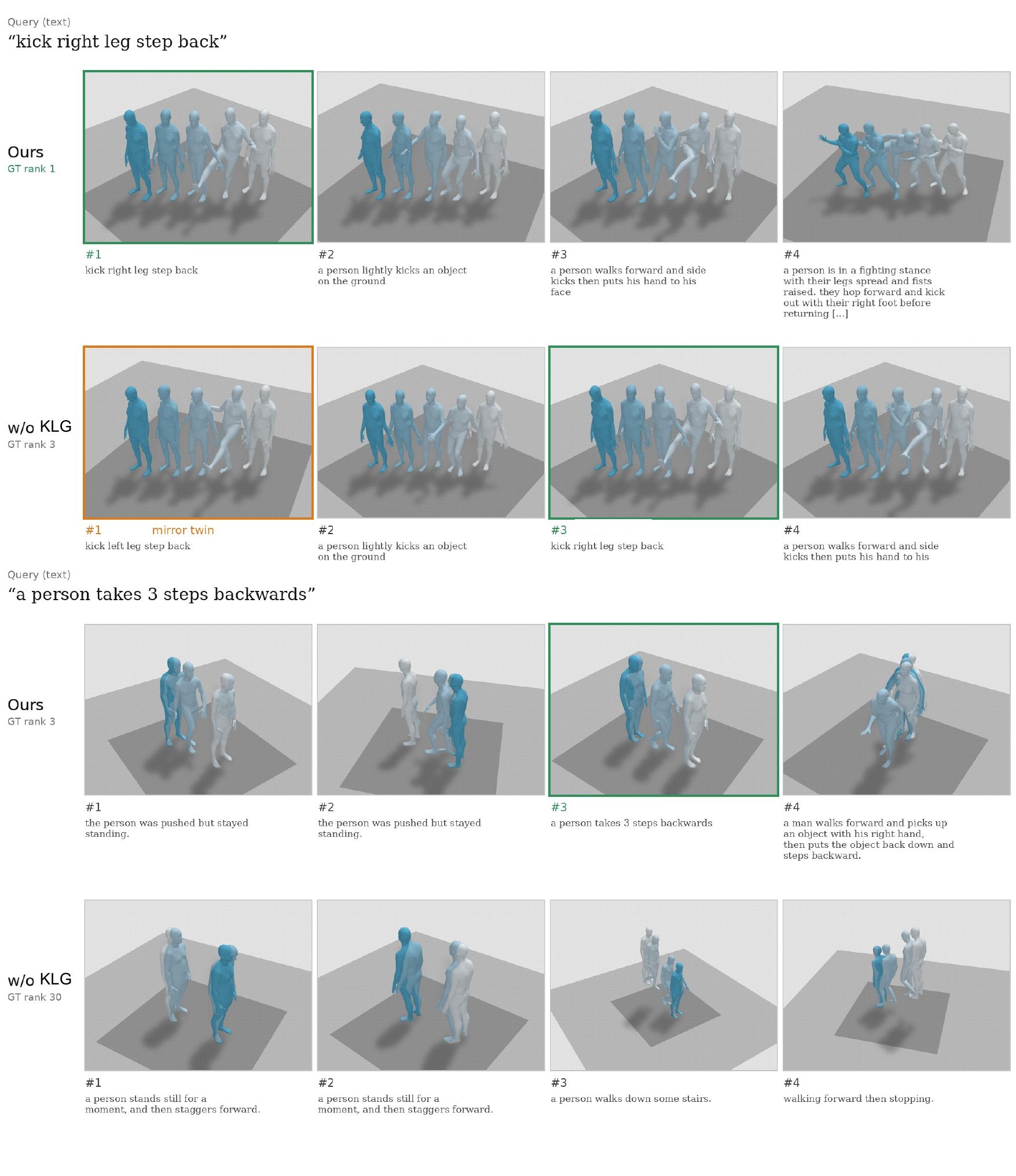}
  \end{center}
  \vspace{-12mm}
  \caption{Qualitative T2M retrieval results on
HumanML3D with and without KLG, illustrating
improved discrimination of left--right and
forward--backward motion attributes.}
  \label{fig:qual_klg}
\end{figure*}

\subsection{Effect of Frozen-Teacher Bank Size}
\label{sec:effect_teacherbanksize_supp}

To investigate the effect of the Frozen-Teacher Bank size on retrieval performance, we compare retrieval results across different bank sizes. As shown in Table~\ref{tab:bank_size}, removing the teacher bank reduces M2T R@1 from 51.73\% to 50.57\%, while T2M performance remains largely unchanged. Performance is relatively stable for bank sizes of 1,024 or larger. These results demonstrate that our method is robust to the choice of bank size.
Furthermore, the limited gains from larger banks suggest that increasing the number of negatives beyond 1,024 offers little additional benefit for retrieval.

%提案手法におけるFrozen-Teacher Bankのバンクサイズが検索性能に与える影響を検証するため，バンクサイズを変化させた際の検索性能を比較した．表?に示すように，バンクサイズが0の場合には検索性能が明確に低下する一方，1024以上では性能の変化はわずかであった．この結果は，提案手法がバンクサイズの設定に対して頑健であることを示している．また，Motion–Video間ではFalse Negativeによる悪影響が比較的小さい一方，バンクサイズの増加によって得られる追加的な学習効果は限定的であることが示唆される．

\begin{table}[t]
\centering
\caption{Effect of the Frozen-Teacher Bank size on
retrieval performance on HumanML3D under the
Small-batch protocol. All models are trained on H+M+N+S.}
\label{tab:bank_size}
\scriptsize
\setlength{\tabcolsep}{2.5pt}
\renewcommand{\arraystretch}{1.08}
\resizebox{\columnwidth}{!}{%
\begin{tabular}{@{}r*{6}{r}@{}}
\toprule
\multirow{2}{*}{Bank size}
& \multicolumn{3}{c}{T2M}
& \multicolumn{3}{c}{M2T} \\
\cmidrule(lr){2-4}\cmidrule(l){5-7}
& R@1$\uparrow$ & R@5$\uparrow$ & MedR$\downarrow$
& R@1$\uparrow$ & R@5$\uparrow$ & MedR$\downarrow$ \\
\midrule
0
& 50.55 & 86.18 & 1.51
& 50.57 & 86.86 & 1.53 \\
1,024
& 50.91 & 86.22 & 1.48
& 51.67 & \redbf{87.48} & \redbf{1.42} \\
4,096
& 50.52 & 86.11 & 1.48
& 51.16 & 87.36 & 1.47 \\
16,384
& \redbf{51.28} & 86.02 & \redbf{1.45}
& \redbf{51.73} & 87.41 & \redbf{1.42} \\
32,768
& 50.71 & \redbf{86.91} & 1.51
& 51.41 & 87.45 & 1.48 \\
\bottomrule
\end{tabular}%
}
\end{table}

\subsection{Generalization Across VLEM Backbones}
\label{sec:backbone_supp}

To investigate the generalizability of our framework across different VLEMs, we additionally evaluate WeMM-Embedding-2B and Qwen3-VL-Embedding-8B, alongside the default WeMM-Embedding-9B, under the same training and evaluation protocols.

Tables~\ref{tab:vlem_backbones}, \ref{tab:permo_backbones}, and \ref{tab:indomain_backbones} report zero-shot retrieval, zero-shot classification, and in-domain retrieval results, respectively. Although performance varies across teacher VLEMs, our framework achieves non-trivial retrieval and classification performance with all three models, suggesting its applicability to different VLEM backbones. Notably, WeMM-2B achieves performance comparable to WeMM-9B on Motion-X, despite its substantially smaller model size.

Interestingly, the overall performance trends are largely consistent with the MMEB-v2~\cite{MMEB_v2} video benchmark, where WeMM-9B, WeMM-2B, and Qwen3-VL-8B achieve scores of 74.3, 70.8, and 67.1, respectively. These results suggest that improvements in VLEM capabilities can translate into stronger motion--language alignment without modifying the proposed framework.

\begin{table}[t]
\centering
\caption{Zero-shot retrieval performance with different VLEM backbones. Results are reported under the Small-batch protocol.}
\label{tab:vlem_backbones}
\scriptsize
\setlength{\tabcolsep}{2.5pt}
\renewcommand{\arraystretch}{1.08}
\resizebox{\columnwidth}{!}{%
\begin{tabular}{@{}l*{6}{r}@{}}
\toprule
\multirow{2}{*}{Teacher VLEM}
& \multicolumn{3}{c}{T2M}
& \multicolumn{3}{c}{M2T} \\
\cmidrule(lr){2-4}\cmidrule(l){5-7}
& R@1$\uparrow$ & R@5$\uparrow$ & MedR$\downarrow$
& R@1$\uparrow$ & R@5$\uparrow$ & MedR$\downarrow$ \\
\midrule

\multicolumn{7}{c}{Test data: \textbf{Motion-X} (Train: H+N+S)} \\
\midrule
WeMM-9B
& \redbf{34.22} & \redbf{66.48} & \redbf{2.98}
& 32.89 & 66.88 & 3.19 \\
WeMM-2B
& 33.59 & 64.92 & 3.19
& \redbf{33.20} & \redbf{67.34} & \redbf{3.06} \\
Qwen3-VL-8B
& 26.25 & 56.41 & 4.60
& 26.95 & 59.53 & 4.28 \\
\midrule

\multicolumn{7}{c}{Test data: \textbf{SnapMoGen} (Train: H+M+N)} \\
\midrule
WeMM-9B
& \redbf{52.89} & \redbf{89.02} & \redbf{1.39}
& \redbf{54.22} & \redbf{89.02} & \redbf{1.34} \\
WeMM-2B
& 42.66 & 81.70 & 1.96
& 45.23 & 82.50 & 1.77 \\
Qwen3-VL-8B
& 32.50 & 68.98 & 2.89
& 37.13 & 73.58 & 2.40 \\
\bottomrule
\end{tabular}%
}
\end{table}

\begin{table}[t]
\centering
\caption{Zero-shot six-class classification performance
on PerMo-Emotion with different VLEM backbones.
All models are trained on H+M+N+S.}
\label{tab:permo_backbones}
\small
\setlength{\tabcolsep}{5pt}
\renewcommand{\arraystretch}{0.99}
\begin{tabular}{@{}lc@{}}
\toprule
Teacher VLEM & Acc. (\%)$\uparrow$ \\
\midrule
WeMM-9B       & \redbf{38.9} \\
WeMM-2B       & 35.9 \\
Qwen3-VL-8B   & 34.1 \\
\bottomrule
\end{tabular}
\end{table}

\begin{table}[t]
\centering
\caption{In-domain retrieval performance on HumanML3D
with different VLEM backbones.
All models are trained on H+M+N+S. Results are reported under the Small-batch protocol.}
\label{tab:indomain_backbones}
\vspace*{-2.5mm}
\scriptsize
\setlength{\tabcolsep}{2.5pt}
\renewcommand{\arraystretch}{1.08}
\resizebox{\columnwidth}{!}{%
\begin{tabular}{@{}l*{6}{r}@{}}
\toprule
\multirow{2}{*}{Teacher VLEM}
& \multicolumn{3}{c}{T2M}
& \multicolumn{3}{c}{M2T} \\
\cmidrule(lr){2-4}\cmidrule(l){5-7}
& R@1$\uparrow$ & R@5$\uparrow$ & MedR$\downarrow$
& R@1$\uparrow$ & R@5$\uparrow$ & MedR$\downarrow$ \\
\midrule
WeMM-9B
& \redbf{51.28} & \redbf{86.02} & \redbf{1.45}
& \redbf{51.73} & \redbf{87.41} & \redbf{1.42} \\
WeMM-2B
& 44.71 & 81.02 & 1.86
& 45.78 & 81.48 & 1.75 \\
Qwen3-VL-8B
& 43.75 & 79.97 & 1.95
& 44.50 & 82.32 & 1.85 \\
\bottomrule
\end{tabular}%
}
\end{table}

\subsection{KLG vs. Auxiliary Classification}
\label{sec:ablation_klg_supp}

In Sec.~\textcolor{cvprblue}{5.8} of the main paper, we compared KLG with
auxiliary classification using binarized kinematics-derived
targets, demonstrating the importance of directly grounding
motion embeddings along language-defined semantic axes.
To further investigate this, we evaluate an auxiliary classification baseline using the same soft targets $y_{i,c}$ and confidence weights $\kappa_{i,c}$ as KLG, instead of binarized targets.
The baseline uses the same confidence-weighted BCE loss and loss weight as KLG, replacing its fixed semantic axes with learned classification heads.

As shown in Table~\ref{tab:klg_soft_aux},
using soft targets and confidence weights yields
modest improvements over binarized auxiliary classification.
Nevertheless, KLG outperforms both auxiliary classification
variants across all retrieval metrics.
Specifically, KLG improves T2M and M2T R@1 by
2.76 and 1.34 percentage points, respectively,
compared with soft-target auxiliary classification.
These results further support the importance of directly
grounding motion embeddings along language-defined semantic
axes, rather than relying on auxiliary classification alone.

\begin{table}[t]
\centering
\caption{Comparison of KLG with auxiliary classification
using binarized targets or the same soft targets and
confidence weights as KLG for in-domain retrieval
on HumanML3D. Results are reported under the Small-batch protocol.}
\label{tab:klg_soft_aux}
\vspace*{-2mm}
\scriptsize
\setlength{\tabcolsep}{2.5pt}
\renewcommand{\arraystretch}{1.08}
\resizebox{\columnwidth}{!}{%
\begin{tabular}{@{}l*{6}{r}@{}}
\toprule
\multirow{2}{*}{Methods}
& \multicolumn{3}{c}{T2M}
& \multicolumn{3}{c}{M2T} \\
\cmidrule(lr){2-4}\cmidrule(l){5-7}
& R@1$\uparrow$ & R@5$\uparrow$ & MedR$\downarrow$
& R@1$\uparrow$ & R@5$\uparrow$ & MedR$\downarrow$ \\
\midrule
Auxiliary classification (binary)
& 47.90 & 84.12 & 1.65
& 50.11 & 85.99 & 1.54 \\
Auxiliary classification (soft)
& 48.52 & 84.38 & 1.59
& 50.39 & 86.13 & 1.52 \\
Ours (KLG)
& \redbf{51.28} & \redbf{86.02} & \redbf{1.45}
& \redbf{51.73} & \redbf{87.41} & \redbf{1.42} \\
\bottomrule
\end{tabular}%
}
\end{table}

%main paperのSec. 5.8ではauxiliary classification using binarized kinematics-derived targetsと比較し，KLGがモーション埋め込みを直接，semantic axesへグランディングさせることの重要性を主張した．さらに，この主張を強化するためにKLGと同様に，soft target $y_{i,c}$とtarget confidence $\kappa_{i,c}$を用いた補助ロスで実験を行う．

%表?に結果を示す．8ではauxiliary classification using binarized kinematics-derived targetsと比較してわずかにモーション検索精度は上昇する一方，KLGが全検索指標で上回っている．具体的にはT2MとM2TのR@1でそれぞれ?%と?%．この結果はmain paperでのKLGがモーション埋め込みを直接，semantic axesへグランディングさせることの重要の主張を強化する．

\subsection{Image-mediated vs. Video-mediated Alignment}
\label{sec:img_vs_video}

As discussed in Sec.~\textcolor{cvprblue}{2.1} of the main paper, MotionCLIP~\cite{MotionCLIP} aligns motion representations with CLIP text and rendered-image embeddings and also investigates training without the text-alignment loss.
In contrast, VMLA learns motion--language embeddings through a frozen video--language teacher without paired motion--text annotations.
This raises a natural question: how does image-mediated alignment compare with the proposed video-mediated alignment?

To investigate this, we construct an image-mediated variant of Ours (Base) using the image embedding capability of WeMM-Embedding-9B.
Specifically, we follow MotionCLIP~\cite{MotionCLIP} in randomly sampling a single frame from a video.
For each of the three rendered videos of a motion, we extract the image embedding of the sampled frame.
During training, one of the three image embeddings is randomly selected at each iteration, following the same viewpoint sampling strategy as Ours (Base).
Both variants use only the contrastive alignment loss, without the Frozen-Teacher Bank, CSLS, or KLG.
We keep the motion encoder, training data, contrastive objective, and text encoder unchanged to examine the effect of the teacher's visual modality.
We evaluate both variants on HumanML3D for in-domain retrieval and SnapMoGen for cross-dataset zero-shot retrieval.

As shown in Table~\ref{tab:image_video_alignment}, video-mediated alignment (Ours (Base)) substantially outperforms image-mediated alignment in both settings.
On HumanML3D, video-mediated alignment improves T2M and M2T R@1 by 21.26 and 18.02 percentage points, respectively.
The improvements are even larger on SnapMoGen, reaching 26.54 and 21.66 percentage points, respectively.
These results demonstrate that the choice of the intermediate visual modality substantially affects motion--language alignment, even when using the same pretrained VLEM.

Notably, MotionCLIP~\cite{MotionCLIP} employs image-based alignment as a complementary source of supervision to text-based alignment and reports a substantial drop in top-1 action recognition accuracy on BABEL-60 when the text-alignment loss is removed (from 40.90\% to 4.54\%).
In contrast, VMLA uses video as the primary modality for semantic knowledge transfer without relying on paired motion--text annotations.
This distinction, together with the consistent improvements in both in-domain and zero-shot retrieval, supports our design choice of video-mediated alignment.

\begin{table}[t]
\centering
\caption{Comparison of image-mediated and video-mediated alignment using WeMM-Embedding-9B.
Both models are trained on HumanML3D (H) without motion--text supervision.
Video corresponds to Ours (Base).
Results are reported under the Small-batch protocol.}
\label{tab:image_video_alignment}
\vspace*{-2.5mm}
\scriptsize
\setlength{\tabcolsep}{2.5pt}
\renewcommand{\arraystretch}{1.08}
\resizebox{\columnwidth}{!}{%
\begin{tabular}{@{}l*{6}{r}@{}}
\toprule
\multirow{2}{*}{Alignment}
& \multicolumn{3}{c}{T2M}
& \multicolumn{3}{c}{M2T} \\
\cmidrule(lr){2-4}\cmidrule(l){5-7}
& R@1$\uparrow$ & R@5$\uparrow$ & MedR$\downarrow$
& R@1$\uparrow$ & R@5$\uparrow$ & MedR$\downarrow$ \\
\midrule
\multicolumn{7}{c}{Test data: \textbf{HumanML3D}} \\
\midrule
Image
& 24.77 & 61.82 & 4.02
& 26.94 & 66.38 & 3.41 \\
Video (Ours (Base))
& \redbf{46.03} & \redbf{82.96} & \redbf{1.77}
& \redbf{44.96} & \redbf{80.54} & \redbf{1.84} \\
\midrule
\multicolumn{7}{c}{Test data: \textbf{SnapMoGen}} \\
\midrule
Image
& 18.49 & 51.55 & 5.47
& 23.49 & 61.37 & 3.95 \\
Video (Ours (Base))
& \redbf{45.03} & \redbf{83.16} & \redbf{1.79}
& \redbf{45.15} & \redbf{82.40} & \redbf{1.79} \\
\bottomrule
\end{tabular}%
}
\end{table}

\fi

\end{document}